\documentclass[10pt,twocolumn]{article}
\usepackage[letterpaper,margin=0.72in,columnsep=0.24in]{geometry}
\usepackage[T1]{fontenc}
\usepackage[utf8]{inputenc}
\usepackage{amsmath,amssymb,booktabs,microtype,graphicx,enumitem,array,xcolor,xurl,xspace,float}
\usepackage[hidelinks]{hyperref}
\usepackage[nameinlink,noabbrev]{cleveref}
\crefname{appendix}{section}{sections}\Crefname{appendix}{Section}{Sections}
\usepackage{placeins,fancyhdr,pgfplots,fvextra}
\pgfplotsset{compat=1.18}
\usepgfplotslibrary{groupplots,fillbetween}
\newcommand{\system}{\textsc{FormaMem}\xspace}


\setlist[itemize,enumerate]{nosep,leftmargin=*}
\hypersetup{pdftitle={FormaMem: Quality-Cost Trade-offs in Mixed Text-Image Memory},pdfauthor={Alvin Liu, Cheng Zhou, Yingchun Li, Amy Song, Leong He, Felix Li}}
\title{FormaMem: Quality-Cost Trade-offs\\in Mixed Text-Image Memory}
\author{Alvin Liu \quad Cheng Zhou \quad Yingchun Li\\
Amy Song \quad Leong He \quad Felix Li\\[0.4em]
\normalsize NVIDIA\\[0.3em]
\normalsize Correspondence: \texttt{alvliu@nvidia.com}}
\date{}
\newcommand{\EndpointFOne}{56.53}
\newcommand{\EndpointDelta}{0.60}
\newcommand{\EndpointLo}{-2.91}
\newcommand{\EndpointHi}{4.15}
\newcommand{\EndpointExtra}{31.91}
\newcommand{\RFiftyFOne}{51.94}
\newcommand{\RFiftyDelta}{4.74}
\newcommand{\RFiftyLo}{1.38}
\newcommand{\RFiftyHi}{8.26}
\newcommand{\RFiftySaving}{1.05}

\begin{document}\raggedbottom\maketitle
\begin{abstract}
Long memory banks increase the input cost of question answering.
DeepSeek-OCR demonstrates the feasibility of compressing text through
visual encoding. Building on this finding, we ask whether combining text
and images improves the quality-cost trade-off for question answering.
We present \system, a framework that retains every memory unit exactly
once and fixes its representation before future questions are known.
We compare text, image, and mixed inputs within a single request,
evaluating fixed layouts and calibrated selection policies using answer
quality and complete native input cost. Experiments across models and QA
workloads reveal distinct trade-offs. On HotpotQA-derived memories, a
calibration-selected fixed mixture with MiniCPM-V-4.5 improves answer
F1 over both all-text and all-image inputs while using 53.5\% fewer
input tokens than all-text. Other tested models exhibit length-dependent
text/image crossovers or continue to favor text. Simple fixed mixtures
and length-based policies remain competitive with more flexible routing,
and token savings do not imply faster execution. These findings support
mixed text-image memory as a useful but conditional representation
option, whose value depends on the model and workload.
\end{abstract}

\section{Introduction}
Memory banks grow as documents, observations and interactions accumulate,
yet the questions they will need to answer may not be known when the
bank is prepared. Supplying the complete bank retains potentially useful
context but increases input cost, and longer contexts can remain
difficult for models to use effectively \cite{liu2024lost}. We study this
all-memory setting: the source collection is supplied in full for later
question answering. It isolates representation choice, rather than
replacing retrieval-augmented generation or specifying a complete memory
system with retrieval, updating and forgetting.

DeepSeek-OCR \cite{deepseekocr2025} demonstrates that rendered text can
be encoded into compact vision-token sequences and recovered through
OCR under its tested compression settings. This establishes a technical
basis for considering images as a representation of textual memory.
However, OCR fidelity does not establish downstream QA quality.
Visual encoding, complete request construction and reasoning must be
evaluated together.

The resulting question is whether a complete bank should use one uniform
representation, or whether combining text and images can offer useful
answer-quality and complete-input-cost trade-offs. Text preserves direct
lexical access, while rendered pages change how the same content reaches
the model. A mixture varies that access and the native input length
without dropping source units. Its value must be measured in downstream
answers, not inferred from OCR recovery or compression ratio alone.

\system represents every source unit exactly once and fixes the
representation plan before a future query is available. Mixed layouts
supply text and rendered pages in the same request; they are not an
ensemble of answers from separate text-only and image-only requests.
Fixed mixtures provide direct controls for the value of combining
modalities. A second option uses one-time offline development-QA
calibration to select a policy; at deployment that policy uses
source-only features, without access to future questions, answers or
evidence labels.

Our results distinguish three outcomes. On MiniCPM-V-4.5, a fixed
mixture improves answer F1 over both uniform representations while
reducing complete input cost relative to text. On Qwen3-VL-8B, the
preferred text/image endpoint changes with memory length, but the
available results do not establish a consistent advantage for mixing
over the better endpoint. Qwen3.8-27B, Nemotron and Gemma provide
contrasting cases in which optical conversion has not established a
consistent quality gain. These models are evaluated in their stated
length ranges and execution profiles, not as a matched architecture
experiment. Cross-task comparisons further show that natural QA at
original lengths generally favors text. In long QASPER memories with
the target content placed first, however, a mixed layout exceeds both
endpoints in F1 while reducing input relative to text. Mixed-layout
benefits are therefore not unique to HotpotQA, but remain dependent on
task, length and layout. We make three contributions:
\begin{itemize}
\item A complete-memory comparison framework that retains every source
unit while varying text, image and mixed representations within one
model request (\textbf{RQ1}).
\item A length-resolved characterization of mixed-layout benefits,
text/image endpoint crossovers and model-dependent limits, with
complete-input accounting and explicit task boundaries (\textbf{RQ1}).
\item An assessment of calibrated selection against fixed mixtures and
simple calibrated controls (\textbf{RQ2}), with a distinction between
token savings and measured execution cost.
\end{itemize}

\section{Mixed-Memory Setting and Selection}
\label{sec:method}
\subsection{Complete content before the question}
Let $M=(m_1,\ldots,m_N)$ be an ordered memory bank and $\pi_c(M)$ its
serialization under candidate $c$. Each unit appears exactly once,
either as text or within a rendered page, preserving source order:
\begin{equation}
\sum_{a\in\pi_c(M)}\mathbf{1}[m_i\text{ is represented by }a]=1.
\end{equation}
Future questions, answers and supporting-fact labels are unavailable
when the plan is selected. The question is attached to the model input
only after the source content and routing plan are frozen. Validation
answers and supporting-fact labels are used only for evaluation.
Offline calibration uses development QA labels; deployment selects a
representation from the source memory alone.

The seven candidates are TT (all-text), II (all-image), IT50/TI50
(images for the first/second half of the pages), and R025/R050/R075
(nominal image-page fractions of 25/50/75\%, selected by a frozen
source-ID/page hash). Page counts are rounded by the frozen codec.
Hash allocation does not select by semantic relevance. Mixed layouts
interleave the selected images and remaining text in one native model
request. We do not retrieve, summarize or delete content to meet capacity.

\subsection{Policies and fitting}
Calibration proceeds as follows:
\begin{align}
\phi_r &= \operatorname{Calibrate}(\mathcal D_{\rm cal},r,\kappa,\mathcal C),\\
c^*(M)&=\operatorname{Select}_{\phi_r}(x_r(M)),\\
\widehat a&=r(\pi_{c^*(M)}(M),q).
\end{align}
Here $r$ is the fixed multimodal model that answers queries, and
$\kappa$ is the fixed calibration codec. The Router selects a
representation; the model generates an answer. An OCR model used for
independent fidelity checks is not an additional answering stage.
Only the last step sees the deployment question. The configuration
includes the checkpoint, tokenizer, processor, rendering and decoding
settings. Changes to source serialization or its features remain
adaptations even when numeric thresholds are reused, and are reported
as such.

We compare two policy families. A token-length rule partitions source
length into one to three bins, assigning one candidate to each bin.
Calibration searches at most 63 quantile boundaries, with at least
5\% of training conditions in each bin. Ridge-7 predicts EM/F1 losses
relative to TT from fourteen source/candidate features, including
length, page allocation and native cost, and routes by predicted F1
loss. TT loss is anchored at zero. The implemented objective prioritizes
quality, breaking quality ties by cost; the cost-penalty weight is zero.
We do not claim an optimized cost frontier.

Grouped nested cross-validation uses five outer folds, three inner
folds and three fixed split seeds; all source-linked conditions remain
in the same group. Ridge regularization is chosen from
$\{0.1,1,10,100\}$. Its inner criterion is prediction mean squared
error (MSE), averaged over both EM/F1 loss targets and held-out rows;
among candidates within $10^{-12}$ of the minimum, larger regularization
is preferred. The length-policy family minimizes inner mean routed F1
loss, breaking ties in favor of fewer bins. Outer-fold policy-family
selection first maximizes macro routed F1, then minimizes the worst
gap across scales to the best fixed-candidate mean, with exact ties
favoring the length family. Each budget of 30/60/100 banks selects
its own policy. These nested budgets and split seeds are not independent
calibration replications.

For MiniCPM, the full-budget rule is:
\begin{equation}
c^*(M)=\begin{cases}
\mathrm{TT},&T<12579,\\
\mathrm{R050},&12579\leq T<20014.5,\\
\mathrm{R075},&T\geq20014.5.
\end{cases}\label{eq:deployed}
\end{equation}
Under the historical definition, $T$ sums the token counts of separately
tokenized paragraph strings containing PID, title and body. It excludes
joining text, the question and request template. The natural-context
study instead uses raw context length; \cref{sec:natural} describes
this adaptation.

\subsection{Input cost and statistical reporting}
\paragraph{Complete input cost.}
For a fixed answering model $r$, we measure the complete native request
length as $C_r(M,q,c)=|\operatorname{Processor}_r(\pi_c(M),q,p)|$.
Here $M$ is the memory bank, $q$ the question, $c$ the candidate
representation, and $p$ the fixed instructions and request template.
The count includes text, visual positions, separators and template
tokens after native preprocessing. For the selected candidate $c^*(M)$,
which may be all-text, all-image or mixed, aggregate savings relative
to TT are:
\begin{equation}
S_r=1-\frac{\sum C_r(M,q,c^*)}{\sum C_r(M,q,\mathrm{TT})}.
\end{equation}
Both sums cover the same paired evaluation conditions. This ratio of
totals differs from the mean of individual cost ratios.

\paragraph{What tokens do not measure.}
Counts depend on the model's tokenizer and visual preprocessing, not
only on the source image. Native tokens support input-cost comparisons
within a model, but are not cross-model units of compute, storage
bytes, money or time. For the measured configuration, we report memory
preparation time, query time and peak GPU memory in Appendix D.4.
Input savings alone do not imply a runtime advantage.

\paragraph{Paired statistical units.}
We compare methods under the same source and question conditions before
aggregation. Repeated questions, lengths, candidates and output aliases
do not add independent memory banks; source-overlap grouping is
specified for each study. An interval crossing zero establishes neither
equivalence nor noninferiority. Uncertainty estimation and comparison
adjustments are detailed in \cref{sec:uncertaintycomparisons}.

\section{Experimental Setup}
\subsection{Datasets and memory-bank construction}
The original four-model HotpotQA-derived study \cite{yang2018hotpotqa}
uses 100 calibration banks and 100 new validation banks, each with one
original QA pair and a fixed paragraph order. Construction retains the
question's complete original ten-paragraph context, then adds complete
paragraphs from other examples under a source-selection rule that does
not use the question, answer or evidence labels. Each length takes the
corresponding prefix of the same source stream. These paragraphs are
then deterministically ordered using a fixed seed; every representation
uses the same content and order for a given bank and length. Preserving
order here means preserving the constructed bank's order, not the
original dataset ordering. Early pilots informed development. The four
models share this cohort and are not independent-source replications.
\Cref{tab:setup} summarizes the main comparisons and length extensions.

The completed Qwen3-VL-8B-Instruct replication retains the historical
100 calibration and 100 validation banks, extending each bank's
original 200 paragraphs with complete donors chosen by source-only
rules. Current calibration and validation sources are disjoint, but
historical donors may be reused; this is not a fresh-source confirmation.
Additional QA, web and natural-context studies use their own cohorts
and protocols. Source reuse and statistical units are summarized in
\cref{tab:studies}; transfer results are reported separately by study.

\subsection{Models and input configuration}
\begin{table*}[t]
\centering\small\setlength{\tabcolsep}{4pt}
\renewcommand{\arraystretch}{1.15}
\begin{tabular}{@{}>{\raggedright\arraybackslash}p{0.15\textwidth}
>{\raggedright\arraybackslash}p{0.27\textwidth}
>{\raggedright\arraybackslash}p{0.30\textwidth}
>{\raggedright\arraybackslash}p{0.21\textwidth}@{}}\toprule
Study & Model & Paragraphs per bank & Candidate layouts \\\midrule
Calibration and validation & MiniCPM-V-4.5
& 60, 100, 160, 200 & All seven \\[3pt]
Calibration and validation & Qwen3-VL-8B-Instruct
& 480, 800, 1280, 1600 & All seven \\\midrule
Length sweep & MiniCPM-V-4.5
& 20, 60, 100, 120, 140, 160, 180, 200 & TT, II, IT50, TI50 \\[3pt]
Image-fraction sweep & MiniCPM-V-4.5
& 100, 200 & 0\%--100\% images, in 10\% steps \\\midrule
Model-dependence comparison & Qwen3.8-27B
& 60, 100, 160, 200 & All seven \\[3pt]
Model-dependence comparison & Nemotron 3 Nano Omni
& 60, 100, 160, 200 & All seven \\[3pt]
Model-dependence comparison & Gemma-4-12B-it
& 60, 100, 160, 200 & All seven \\\midrule
Length extension & Qwen3.8-27B
& 200, 300, 400, 600, 800, 1000 & TT, II, R050, R075 \\[3pt]
Length extension & Nemotron 3 Nano Omni
& 200, 300, 400, 600, 800, 1000 & TT, II, R050, R075 \\[3pt]
Length extension & Gemma-4-12B-it
& 200, 300, 400, 600, 800, 1000 & TT, II, R050, R075 \\
\bottomrule\end{tabular}
\caption{HotpotQA-derived memory experiments. Each calibration/validation
study uses 100 calibration and 100 validation banks. The MiniCPM length
and image-fraction sweeps each evaluate 200 banks and are analyzed
separately from calibration/validation. The original MiniCPM,
Qwen3.8-27B, Nemotron and Gemma comparisons share a cohort; length
extensions reuse those validation banks, retaining the original bank
as the statistical unit. TT and II denote all-text and all-image.
R050 and R075 use a fixed hash rule to represent nominally 50\% and
75\% of pages as images, leaving the rest as text. All seven layouts
are defined in Section 2.1. Models and lengths use their reported
execution profiles; this is not an architecture comparison under a
uniform context or compute budget.}
\label{tab:setup}
\end{table*}
Execution profiles and complete results appear in
\cref{sec:qwen-full,sec:model-boundaries,tab:longmatrix}. Both calibration
studies use native BF16, greedy decoding and a 256-token output cap,
with thinking disabled where supported. The original four-model study
has a total budget of 40,960 tokens. Qwen8B uses BF16/SDPA within its
262,144-token native context, with a preparation-stage cap of 224,000
input tokens and 256 tokens reserved for the answer. Checkpoint
revisions and runtime details are given in
\cref{tab:models,sec:qwen-full-details}.

For the same 1024$\times$1024 Unicode-v2 pages containing ten paragraphs
each, measured visual positions are 320 for MiniCPM, 1024 for
Qwen3.8-27B, Nemotron and Qwen8B, and 529 for Gemma. The all-image visual
position count relative to complete TT input is
25.11/80.20/80.53/42.20\% for MiniCPM/Qwen27B/Nemotron/Gemma and
78.88\% for Qwen8B. These are within-model ratios of totals across
validation banks and lengths
(\cref{tab:fixed-layout-input,tab:qwen-full-matrix}). The configurations
jointly vary relative visual input length and visual-reading ability.
Visual positions alone are not complete request cost. Equal page
pixels do not imply equal native sequence length or compute. Different
length ranges and execution profiles do not provide a controlled
model-size comparison. The main representation comparisons and Router
calibration do not update answering-model weights; separate DeepSeek-OCR
QA LoRA controls appear in \cref{sec:readercontrols}. Capacity checks
retain complete native IDs and masks without truncating source content;
failures and answers reaching the output cap remain reported.

\subsection{Comparisons and metrics}
Both calibration studies compare all seven layouts on the same banks,
questions and orders. Policies are fitted using calibration QA and
frozen before validation QA is attached. Every representation receives
all paragraphs; only the encoding changes. Questions become available
after the storage plan is fixed, and validation answers are used only
for scoring. Repeated lengths and candidate requests do not increase
the independent sample size. Fixed mixtures, calibration-selected
fixed layouts and simpler calibrated rules provide distinct controls;
follow-up studies retain their stated candidate sets. Mixed-layout
advantages, text/image endpoint crossovers and selection gains are
evaluated separately, as defined in \cref{sec:studyinventory}.

\paragraph{Evaluation metrics.}
Quality means performance under each task's own metric. HotpotQA,
SQuAD, QASPER and MuSiQue use dataset-specific answer F1 definitions,
with EM reported where recorded. QuALITY and LongBench-v2 use four-way
multiple-choice accuracy; Mind2Web uses offline task-macro step success.
For MS MARCO transfer, we present post-hoc ROUGE-L and BLEU-1 before
the historical custom answer-F1 diagnostic. Layouts within a study
share prompts and scoring (\cref{sec:prompt}). Primary HotpotQA scores
weight four lengths equally within each bank; other multi-question
studies specify source- or question-level aggregation. These constructed
memory tasks use dataset metrics with the adaptations in
\cref{sec:metriccontracts}; datasets and cohorts are never pooled.
Cost counts the complete native request as defined in Section 2.3,
including prompt and image overhead rather than visual positions alone.
Comparisons preserve paired source units and source-overlap groups;
uncertainty details appear in \cref{sec:uncertaintycomparisons}.

\section{RQ1: Mixed-Memory Trade-offs}
The value of mixed memory depends on the choices it offers between
answer scores and complete input cost. We first show mixed-layout
benefits on MiniCPM, then use Qwen3-VL-8B to examine their dependence
on model, length and image fraction. Scores here are answer F1 under
the stated generation settings, not direct measures of semantic
accuracy or lossless compression. Other models and natural-QA studies
further delimit the scope of these results.

\begin{table}[t]
\centering\small\begin{tabular}{@{}lrrr@{}}\toprule
Policy & F1 & Input & Input/TT \\\midrule
TT & 45.87 & 16,569 & 1.000 \\
II & 47.85 & 4,433 & 0.268 \\
Fixed R050 & 54.81 & 10,501 & 0.634 \\
Fixed R075 & 55.52 & 7,701 & 0.465 \\
TT/II length rule & 56.53 & 7,553 & 0.456 \\
Frozen Router & 57.12 & 9,963 & 0.601 \\
\bottomrule\end{tabular}

\caption{MiniCPM representations and selection policies on the same
100 validation banks. Cost counts complete native input tokens.
F1 is averaged equally over 60, 100, 160 and 200 paragraphs within
each bank, then over the 100 banks. Fixed R050/R075 jointly supply
text and images; R075 is calibration-selected. The TT/II rule is a
retrospective control fitted only on the calibration set.}
\label{tab:endpoint}
\end{table}
\subsection{MiniCPM: benefits and conditions of mixing}
\label{sec:minicpm-mixed}
\begin{figure*}[t]
\centering\begin{tikzpicture}
\begin{groupplot}[group style={group size=3 by 1,horizontal sep=0.085\textwidth},
width=0.29\textwidth,height=4.8cm,grid=major,grid style={gray!18},
tick label style={font=\scriptsize},label style={font=\small},title style={font=\small},
legend style={font=\scriptsize,draw=none,at={(0.5,-0.32)},anchor=north,legend columns=2},
scaled ticks=false]
\nextgroupplot[title={(a) Memory length},xlabel={Paragraphs per bank},ylabel={Answer F1 (\%)},
xmin=20,xmax=200,ymin=0,ymax=100,xtick={20,60,100,140,180,200},
x tick label style={rotate=45,anchor=east},ytick={0,20,40,60,80,100}]
\addplot[blue!70!black,thick,mark=*,mark size=1.6pt] coordinates {(20,84.7283574269) (60,74.1081271291) (100,53.9221783349) (120,46.3664544653) (140,33.9881632823) (160,27.4283755727) (180,19.4129391764) (200,14.349930436)};
\addlegendentry{TT}
\addplot[orange!90!black,thick,mark=square*,mark size=1.6pt] coordinates {(20,52.1778664075) (60,49.0561993562) (100,47.2260582011) (120,47.6371031746) (140,44.1296035285) (160,43.1741452991) (180,41.7973877724) (200,39.4349002849)};
\addlegendentry{II}
\addplot[teal!80!black,thick,mark=triangle*,mark size=1.6pt] coordinates {(20,72.9716320716) (60,64.1711640212) (100,57.6696320048) (120,55.4110252197) (140,49.5037888394) (160,40.93641666) (180,32.2938667625) (200,27.8272585407)};
\addlegendentry{IT50}
\addplot[red!75!black,thick,mark=diamond*,mark size=1.6pt] coordinates {(20,67.9143257614) (60,62.5142116054) (100,54.8343257453) (120,50.494585514) (140,45.9193269731) (160,41.1303338704) (180,35.7381860227) (200,32.4162104528)};
\addlegendentry{TI50}
\nextgroupplot[title={(b) Image fraction and quality},xlabel={Image-encoded paragraphs (\%)},ylabel={Answer F1 (\%)},xmin=0,xmax=100,xtick={0,20,40,60,80,100},ymin=0,ymax=100,ytick={0,20,40,60,80,100}]
\addplot[blue!70!black,thick,mark=*,mark size=1.6pt] coordinates {(0,65.1382467826) (10,64.8793619308) (20,63.7603401458) (30,65.6061150778) (40,64.3886242296) (50,63.7500480397) (60,60.987655236) (70,60.809364032) (80,58.0739914225) (90,55.6393092415) (100,55.9157022607)};
\addlegendentry{100 para.}
\addplot[red!75!black,thick,mark=square*,mark size=1.6pt] coordinates {(0,18.5105895098) (10,22.7389661552) (20,24.7094908385) (30,31.8135518523) (40,35.8330828685) (50,39.9444819456) (60,44.4225492933) (70,47.809063993) (80,49.0917820936) (90,48.8283531284) (100,49.2648545899)};
\addlegendentry{200 para.}
\nextgroupplot[title={(c) Image fraction and cost},xlabel={Image-encoded paragraphs (\%)},ylabel={Complete input (k tokens)},xmin=0,xmax=100,xtick={0,20,40,60,80,100},ymin=0,ymax=30,ytick={0,10,20,30}]
\addplot[blue!70!black,thick,mark=*,mark size=1.6pt] coordinates {(0,12.82326) (10,11.882015) (20,10.9422783333) (30,9.99889) (40,9.05006) (50,8.12124833333) (60,7.17931) (70,6.23619333333) (80,5.301285) (90,4.36198) (100,3.424415)};
\addlegendentry{100 para.}
\addplot[red!75!black,thick,mark=square*,mark size=1.6pt] coordinates {(0,25.65487) (10,23.7891883333) (20,21.9026283333) (30,19.997625) (40,18.109855) (50,16.2232966667) (60,14.3275166667) (70,12.44781) (80,10.53217) (90,8.66018) (100,6.784415)};
\addlegendentry{200 para.}
\end{groupplot}
\end{tikzpicture}
\caption{MiniCPM length, image fraction and complete input cost.
(a) Four fixed layouts across eight lengths; (b--c) eleven image
fractions at 100/200 paragraphs. The length and fraction studies each
contain 200 banks and are analyzed separately; three paired repetitions
are first averaged within each bank. Image fractions count paragraphs,
not tokens; curves show measured means. All conditions retain complete
memory. Full seven-layout and four-model primary results appear in
\cref{tab:fixed-layout-f1}.}
\label{fig:quality}
\end{figure*}
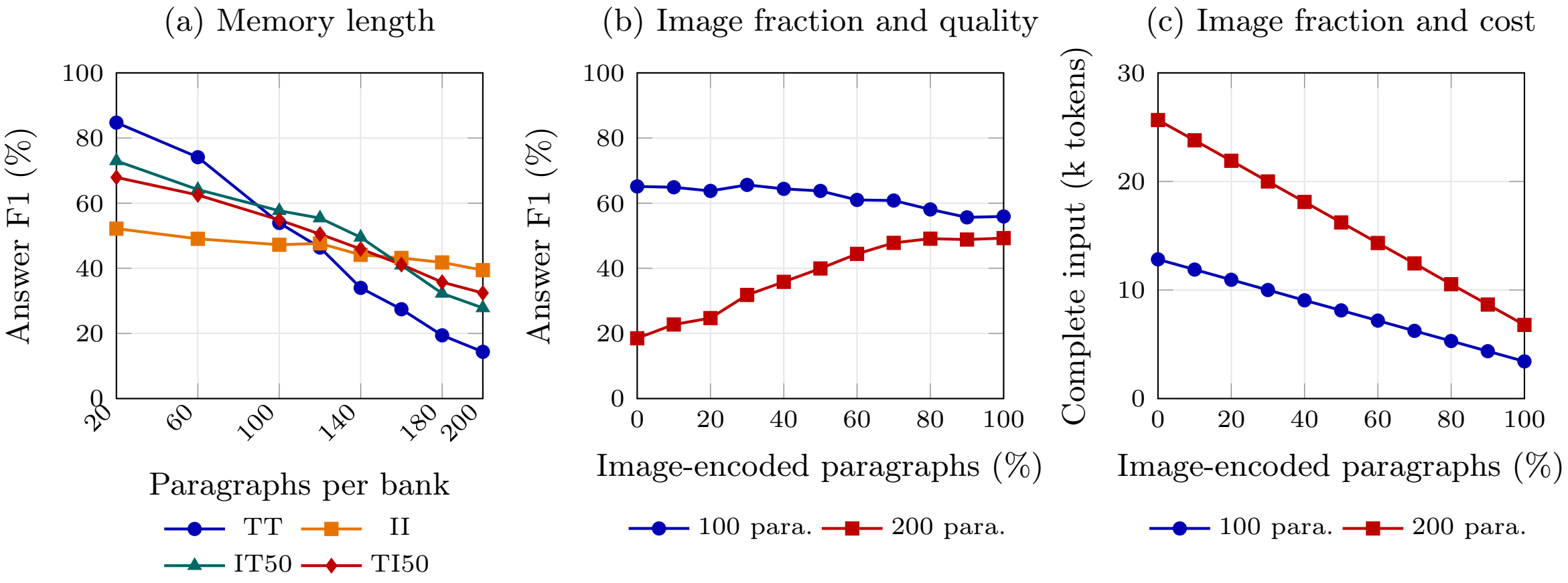
\paragraph{Mixing can improve F1 while reducing complete input.}
On MiniCPM, fixed R050 and R075 reach macro F1 of 54.81 and 55.52,
versus 45.87 for TT and 47.85 for II (\cref{tab:endpoint}). R075 is
a fixed layout selected on calibration data, not an oracle chosen
for the highest validation score. Its mean complete native input falls
from 16,569 to 7,701 tokens, an aggregate reduction of 53.52\%
relative to TT; R050 uses 10,501 tokens. Both mix text and images
within one request, without query-dependent allocation or omitted
source units.

II remains cheapest at 4,433 tokens. Mixing therefore achieves higher
F1 than both endpoints and lower input cost than TT, but is not also
cheaper than II. It offers a useful quality--cost trade-off rather
than dominating both uniform representations on every dimension.

\paragraph{The advantage changes with memory length.}
\Cref{fig:quality}(a) covers 20, 60, 100, 120, 140, 160, 180 and
200 paragraphs. Among the four fixed layouts, TT has the highest
measured mean at 20/60 paragraphs, IT50 at 100/120/140, and II at
160/180/200. At 120 paragraphs, TT, II and IT50 reach 46.37, 47.64
and 55.41 F1; at 200, they reach 14.35, 39.43 and 27.83. Mixing
has higher mean F1 at some intermediate lengths, but is not best at
every length. These mean rankings do not establish that every
individual difference is statistically significant.

\paragraph{There is no universally optimal image fraction.}
The fraction study fixes each question's memory at 100 or 200 paragraphs
on the same 200 banks and sweeps image fractions from 0\% to 100\%
in 10-percentage-point steps. At 100 paragraphs, 0/50/100\% images
give F1 of 65.14/63.75/55.92; at 200, the corresponding values are
18.51/39.94/49.26. Increasing the image fraction generally lowers F1
in the former condition and raises it in the latter, with local
fluctuations in both. Complete input cost, however, decreases with
image fraction at both lengths: from 12,823 to 3,424 tokens at 100
paragraphs, and from 25,655 to 6,784 at 200. All fraction conditions
fit the input capacity, so these quality changes are not caused by
scoring overflows as zero. Input savings and answer scores must be
measured separately; one fixed image fraction is not optimal across
lengths.

\paragraph{Allocation matters even at the same fraction.}
At 200 paragraphs in the 100-bank primary study, IT50, TI50 and R050
all use 50\% images but reach 26.26, 33.43 and 39.85 F1, respectively.
An equal fraction does not imply equal converted content or positions,
so fraction alone does not specify a layout. This comparison motivates
studying allocation, but does not isolate position from content effects
or show that a content-aware Router outperforms fixed random allocation.
MiniCPM thus supports improved F1--input-cost trade-offs under particular
conditions. Benefits depend on length, image fraction and allocation,
not simply on using two modalities.

\subsection{Qwen3-VL-8B: model and length dependence}
\label{sec:qwen-full}
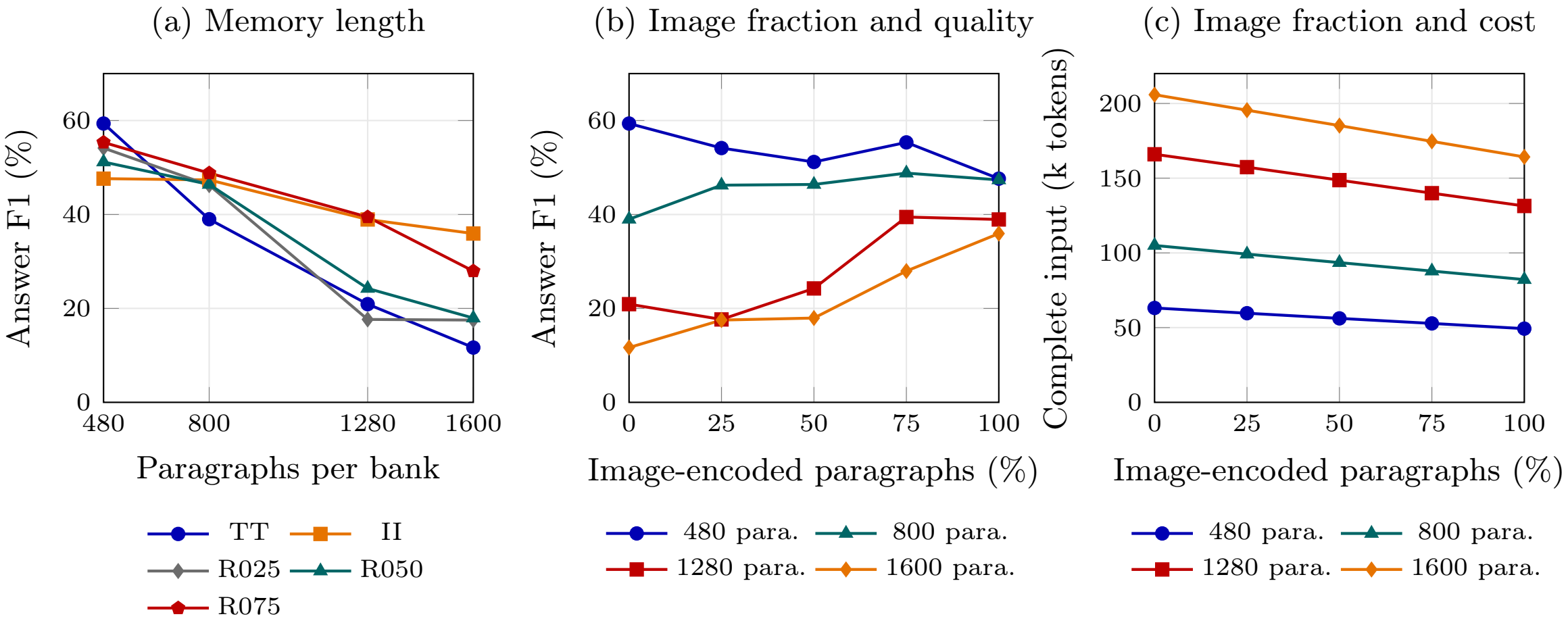
\begin{figure*}[t]
\centering\begin{tikzpicture}
\begin{groupplot}[group style={group size=3 by 1,horizontal sep=0.085\textwidth},
width=0.29\textwidth,height=4.8cm,grid=major,grid style={gray!18},
tick label style={font=\scriptsize},label style={font=\small},title style={font=\small},
legend style={font=\scriptsize,draw=none,at={(0.5,-0.32)},anchor=north,legend columns=2},
scaled ticks=false]
\nextgroupplot[title={(a) Memory length},xlabel={Paragraphs per bank},ylabel={Answer F1 (\%)},
xmin=480,xmax=1600,ymin=0,ymax=70,xtick={480,800,1280,1600},
xticklabels={480,800,1280,1600},ytick={0,20,40,60}]
\addplot[blue!70!black,thick,mark=*,mark size=1.6pt] coordinates {(480,59.3636324877) (800,38.9857536136) (1280,20.9042386887) (1600,11.6617716315)};
\addlegendentry{TT}
\addplot[orange!90!black,thick,mark=square*,mark size=1.6pt] coordinates {(480,47.6270679252) (800,47.3598842779) (1280,38.9366186345) (1600,35.9406190795)};
\addlegendentry{II}
\addplot[gray!85!black,thick,mark=diamond*,mark size=1.6pt] coordinates {(480,54.1419084066) (800,46.2384019639) (1280,17.6507466499) (1600,17.5176430962)};
\addlegendentry{R025}
\addplot[teal!80!black,thick,mark=triangle*,mark size=1.6pt] coordinates {(480,51.1776878176) (800,46.3933636866) (1280,24.2531733852) (1600,17.9457150131)};
\addlegendentry{R050}
\addplot[red!75!black,thick,mark=pentagon*,mark size=1.6pt] coordinates {(480,55.3480947362) (800,48.809634246) (1280,39.4590555458) (1600,27.9495579745)};
\addlegendentry{R075}
\nextgroupplot[title={(b) Image fraction and quality},xlabel={Image-encoded paragraphs (\%)},ylabel={Answer F1 (\%)},xmin=0,xmax=100,xtick={0,25,50,75,100},ymin=0,ymax=70,ytick={0,20,40,60}]
\addplot[blue!70!black,thick,mark=*,mark size=1.6pt] coordinates {(0,59.3636324877) (25,54.1419084066) (50,51.1776878176) (75,55.3480947362) (100,47.6270679252)};
\addlegendentry{480 para.}
\addplot[teal!80!black,thick,mark=triangle*,mark size=1.6pt] coordinates {(0,38.9857536136) (25,46.2384019639) (50,46.3933636866) (75,48.809634246) (100,47.3598842779)};
\addlegendentry{800 para.}
\addplot[red!75!black,thick,mark=square*,mark size=1.6pt] coordinates {(0,20.9042386887) (25,17.6507466499) (50,24.2531733852) (75,39.4590555458) (100,38.9366186345)};
\addlegendentry{1280 para.}
\addplot[orange!90!black,thick,mark=diamond*,mark size=1.6pt] coordinates {(0,11.6617716315) (25,17.5176430962) (50,17.9457150131) (75,27.9495579745) (100,35.9406190795)};
\addlegendentry{1600 para.}
\nextgroupplot[title={(c) Image fraction and cost},xlabel={Image-encoded paragraphs (\%)},ylabel={Complete input (k tokens)},xmin=0,xmax=100,xtick={0,25,50,75,100},ymin=0,ymax=220,ytick={0,50,100,150,200}]
\addplot[blue!70!black,thick,mark=*,mark size=1.6pt] coordinates {(0,63.15208) (25,59.63905) (50,56.18789) (75,52.80782) (100,49.31924)};
\addlegendentry{480 para.}
\addplot[teal!80!black,thick,mark=triangle*,mark size=1.6pt] coordinates {(0,104.98927) (25,99.1873) (50,93.50922) (75,87.84879) (100,82.15124)};
\addlegendentry{800 para.}
\addplot[red!75!black,thick,mark=square*,mark size=1.6pt] coordinates {(0,166.00595) (25,157.39276) (50,148.69684) (75,139.97171) (100,131.39924)};
\addlegendentry{1280 para.}
\addplot[orange!90!black,thick,mark=diamond*,mark size=1.6pt] coordinates {(0,205.87185) (25,195.4997) (50,185.19113) (75,174.63653) (100,164.23124)};
\addlegendentry{1600 para.}
\end{groupplot}
\end{tikzpicture}
\caption{Qwen3-VL-8B length, image fraction and complete input cost.
(a) Length curves for TT, II and three fixed hash-based mixtures;
(b--c) the five measured fractions at each length. All conditions
use the same 100 validation banks and retain complete content.
Fractions count image-encoded paragraphs. Curves show measured means,
with lines connecting observed points. Paired intervals and macro
comparisons appear in \cref{tab:qwen-full-length,tab:qwen-full-main};
all seven layouts, including IT50/TI50, appear in
\cref{tab:qwen-full-matrix}.}
\label{fig:qwen-full}
\end{figure*}

The complete seven-layout Qwen3-VL-8B comparison covers 100 validation
banks at 480/800/1280/1600 paragraphs. As on MiniCPM, mixing offers
quality--cost trade-offs, but its advantage is more condition-dependent
(\cref{fig:qwen-full}).

\paragraph{Length changes the preferred representation.}
TT/II F1 changes from 59.36/47.63 at 480 paragraphs to 11.66/35.94
at 1600. At the longest condition, TT retains 19.64\% of its
480-paragraph mean (\cref{tab:qwen-full-length}). The endpoint mean
ranking reverses between approximately 63k and 105k native TT input
tokens; this is not a precisely measured threshold. At 800 paragraphs,
the paired II--TT interval is [0.27, 16.63] percentage points, with a
lower bound near zero; intervals at both longer conditions are positive
(\cref{tab:qwen-full-length}).

\paragraph{Intermediate fractions are competitive, not consistently best.}
At 480 paragraphs, R075 reaches 55.35 F1, exceeding II by 7.72 points
[0.79, 14.82] but remaining below TT. At 800 and 1280 paragraphs,
R075 reaches 48.81 and 39.46, the highest means among the seven fixed
layouts. Yet its gains over II are only +1.45 [-6.21, 9.10] and
+0.52 [-6.63, 7.46] points, which do not establish an advantage.
At 1600, II reaches 35.94, above R075 at 27.95. Highest means at a
few lengths therefore do not imply that mixing generally outperforms
both endpoints, nor do the results justify saying mixing is never useful.

\paragraph{Input savings do not guarantee higher scores.}
At every length, increasing the image fraction reduces complete input,
but F1 trends vary by length. At 800 paragraphs, 0/25/50/75/100\%
images give F1 of 38.99/46.24/46.39/48.81/47.36, with approximately
105.0/99.2/93.5/87.8/82.2 thousand complete input tokens. Across the
four lengths, R075 reaches macro F1 of 42.89 versus TT at 32.73,
with 15.69\% less total input. Its gain over II at 42.47 is only
+0.43 [-3.85, 4.71] points, while II saves more input, at 20.91\%.
Mixing is an optional intermediate trade-off, not an established
replacement for both endpoints.

Allocation also affects means at the same 50\% image fraction: at
1280 paragraphs, IT50, TI50 and R050 reach 26.41, 32.44 and 24.25
F1. Fraction alone does not explain layout effects; position and
content remain entangled. Qwen's II input reduction is smaller than
MiniCPM's 73.24\%, consistent with a larger ratio of visual to TT
positions (\cref{tab:fixed-layout-input,tab:qwen-full-matrix}). Different
length ranges and execution profiles prevent attributing this to
architecture alone. The comparison supports model-specific calibration,
not a universal optimal image fraction. Historical bank/donor reuse,
output caps and scoring limits are detailed in
\cref{sec:qwen-full-details}.

\subsection{Model dependence and applicability limits}
\label{sec:model-boundaries}
\label{sec:qwen27main}
Benefits from representation conversion depend on the model. At
60--200 paragraphs, the calibrated Qwen3.8-27B and Nemotron policies
select TT at every length. Gemma selects TT in 391 of 400 bank--length
conditions and R025 in nine, with a slight F1 decline and only 0.16\%
less complete input than all-text (\cref{tab:primary}). In contrast
to MiniCPM's mixed-layout benefits and Qwen8B's length-dependent
endpoint crossover, quality-first selection can also retain all-text.

\begin{figure*}[t]
\centering\begin{tikzpicture}
\begin{groupplot}[group style={group size=3 by 1,horizontal sep=0.03\textwidth},width=0.31\textwidth,height=1.95in,grid=major,grid style={black!8},tick label style={font=\scriptsize},label style={font=\small},title style={font=\small},legend style={font=\scriptsize,draw=none},legend columns=4,every axis plot/.append style={mark size=1.6pt},xtick={200,400,600,800,1000},xmin=155,xmax=1045,xlabel={Paragraphs},ymin=0,ymax=100]
\nextgroupplot[title={Qwen3.8-27B},ylabel={F1 (\%)},legend to name=boundaryquality]
\addplot+[blue!70!black,mark=*] coordinates {(200,80.3790056692533) (300,76.3790056692533) (400,78.8790056692533) (600,80.3790056692533) (800,79.3790056692533) (1000,79.0932913835391)};
\addlegendentry{TT}
\addplot+[orange!85!black,mark=square*] coordinates {(200,71.6375915278392) (300,72.6375915278392) (400,70.9709248611725) (600,71.3042581945059) (800,70.3042581945059) (1000,68.1309248611725)};
\addlegendentry{II}
\addplot+[green!50!black,mark=diamond*] coordinates {(200,80.1518772421249) (300,78.9518772421249) (400,81.1518772421249) (600,79.2932913835391) (800,80.1518772421249) (1000,79.2932913835391)};
\addlegendentry{R050}
\addplot+[red!70!black,mark=pentagon*] coordinates {(200,78.0685439087916) (300,77.5685439087916) (400,76.5185439087916) (600,76.3185439087916) (800,76.8542581945059) (1000,78.5290056692534)};
\addlegendentry{R075}
\nextgroupplot[yticklabels=\empty,title={Nemotron\,3\,Nano\,Omni}]
\addplot+[blue!70!black,mark=*] coordinates {(200,80.612988353236) (300,76.812988353236) (400,78.012988353236) (600,76.7367978770455) (800,79.0510835913313) (1000,77.2891788294265)};
\addplot+[orange!85!black,mark=square*] coordinates {(200,55.3806225333449) (300,54.6806225333448) (400,51.3771579850527) (600,51.5413565966197) (800,51.4279743476338) (1000,49.2914664111259)};
\addplot+[green!50!black,mark=diamond*] coordinates {(200,67.8849238480817) (300,63.6667919799499) (400,61.5203050730274) (600,60.1081339712919) (800,63.4856307435255) (1000,58.177694235589)};
\addplot+[red!70!black,mark=pentagon*] coordinates {(200,64.4962406015038) (300,61.257059314954) (400,59.4144110275689) (600,58.709649122807) (800,57.7152046783626) (1000,56.788953152111)};
\nextgroupplot[yticklabels=\empty,title={Gemma-4-12B-it}]
\addplot+[blue!70!black,mark=*] coordinates {(200,72.9642935888588) (300,70.5132353878006) (400,68.506827059287) (600,69.4066439091038) (800,66.1375962900563) (1000,63.088512040972)};
\addplot+[orange!85!black,mark=square*] coordinates {(200,51.9275362318841) (300,48.712298136646) (400,46.6099038642517) (600,44.6133372729483) (800,42.4838444231768) (1000,40.0228518210077)};
\addplot+[green!50!black,mark=diamond*] coordinates {(200,59.5956548981148) (300,58.6277977552577) (400,54.9810776942356) (600,54.0486365702166) (800,51.8824221210502) (1000,51.2212112876426)};
\addplot+[red!70!black,mark=pentagon*] coordinates {(200,58.7518718293318) (300,55.7566337340937) (400,54.6265320910973) (600,50.0408656099285) (800,47.1237671223495) (1000,48.1858088246086)};
\end{groupplot}
\end{tikzpicture}
\par\smallskip\ref{boundaryquality}
\caption{\textbf{Model-dependence limits extended to 1,000 paragraphs.}
Each panel shows six measured lengths and four fixed layouts on the
same 100 validation banks. The frozen Router still selects TT.
Input budgets and execution settings are not constant throughout or
matched to Qwen8B. Lines therefore show means under their respective
conditions, without attributing differences solely to length or model
architecture. Complete values and paired comparisons appear in
\cref{tab:longmatrix,sec:long}.}
\label{fig:model-boundaries}
\end{figure*}
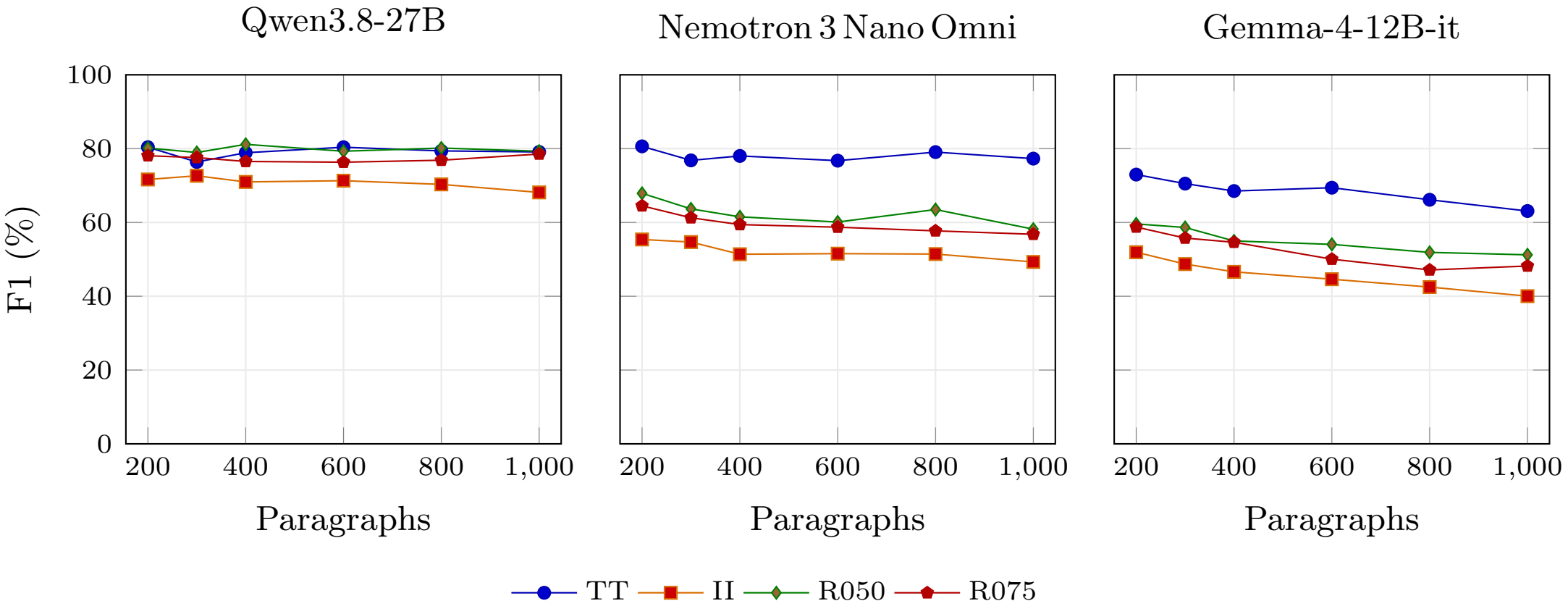

\begin{table*}[t]
\centering\small\setlength{\tabcolsep}{5pt}
\begin{tabular}{@{}lrrrrrrrr@{}}\toprule
& \multicolumn{2}{c}{TT} & \multicolumn{2}{c}{II} & \multicolumn{2}{c}{R050} & \multicolumn{2}{c}{R075} \\
Model & F1 & Input (k) & F1 & Input (k) & F1 & Input (k) & F1 & Input (k) \\\midrule
Qwen3.8-27B & 79.09 & 124.23 & 68.13 & 102.68 & 79.29 & 113.52 & 78.53 & 108.02 \\
Nemotron 3 Nano Omni & 77.29 & 123.71 & 49.29 & 103.27 & 58.18 & 113.56 & 56.79 & 108.34 \\
Gemma-4-12B-it & 63.09 & 121.92 & 40.02 & 53.18 & 51.22 & 87.61 & 48.19 & 70.32 \\
\bottomrule\end{tabular}

\caption{Quality and complete native input at the longest measured
condition (1,000 paragraphs) for three models. F1 uses a 0--100 scale;
input is the sequence length actually processed (thousand tokens),
including question and request overhead. Every cell uses 100 banks.
The table summarizes the longest condition for all models in
\cref{fig:model-boundaries}. Execution profiles and comparison limits
are given in the appendix; input tokens are not compute-equivalent
units across models.}
\label{tab:boundary-cost}
\end{table*}

Extending to 1,000 paragraphs does not reveal a consistent mixed-layout
advantage for these three models (\cref{fig:model-boundaries}). Qwen27B's
R050 mean exceeds TT at some lengths. Averaging equally over
600/800/1000 paragraphs gives F1 of 79.58 and 79.62, respectively,
with 8.70\% fewer complete input tokens for R050. The paired F1
difference is -0.04 percentage points [-4.89, 4.58]
(\cref{tab:qwen27macro}). Although the means are close, the interval
includes some quality loss; the means alone do not establish unchanged
quality. Nemotron and Gemma have higher mean TT F1 than II, R050
and R075 at every extended length. \Cref{tab:boundary-cost} gives
1,000-paragraph scores and input counts to show these quality--cost
differences. Similar costs arise at shorter lengths: for Gemma at
60--200 paragraphs, II reduces complete input by 57.17\% but lowers
F1 from 74.85 to 54.88.

Qwen8B and Qwen27B differ despite belonging to the same model family,
so family membership alone does not determine a suitable representation.
Their sizes, length ranges and execution settings are not matched,
however, so this observation cannot be attributed solely to architectural differences.
These extensions append background after the original 200 paragraphs,
keeping relevant evidence positions unchanged; they do not test moving
evidence farther back (\cref{sec:long}). Layouts should therefore be
chosen using measured quality and input cost for the target model and
memory conditions, not an assumption that more images are better.

\subsection{Cross-task trade-offs at original lengths}
\label{sec:fourqa}
To test representation trade-offs beyond HotpotQA, we use the same
MiniCPM-V-4.5 model on QASPER \cite{dasigi2021qasper},
MuSiQue-Answerable \cite{trivedi2022musique} and QuALITY
\cite{pang2022quality}, comparing all-text, all-image and two fixed
half-image layouts. This section retains each task's complete original
context without adding background; the next holds target content fixed
while increasing memory length. Layouts use identical content and
questions, without retrieval, model fine-tuning or Router fitting.

\begin{table*}[t]
\centering\small\setlength{\tabcolsep}{6pt}
\begin{tabular}{@{}llrrrr@{}}\toprule
Dataset (sources / questions) & Metric & TT & II & TI50 & IT50 \\\midrule
QASPER (200 / 472) & F1 & 45.69 & 35.46 & 42.97 & 39.94 \\
 & Savings (\%) & 0.00 & 50.41 & 16.13 & 30.69 \\
MuSiQue (200 / 200) & F1 & 42.07 & 19.62 & 32.65 & 34.04 \\
 & Savings (\%) & 0.00 & 70.14 & 27.74 & 35.59 \\
QuALITY (100 / 200) & Accuracy & 74.00 & 62.00 & 71.00 & 69.00 \\
 & Savings (\%) & 0.00 & 28.34 & 10.69 & 15.66 \\
\bottomrule\end{tabular}

\caption{Cross-task comparisons at original lengths. Within each task,
layouts use the same model and complete content, without added
background. Scores are source-macro percentages; QuALITY uses accuracy
rather than F1. Savings are relative to TT, computed from total
complete input tokens on the same questions. Different metrics and
source cohorts are not pooled. TI50 keeps the front half as text;
IT50 keeps the back half as text, with page rounding.}
\label{tab:fourqa}
\end{table*}

Across all three tasks, all-text has the highest overall mean score,
all-image has the lowest input cost, and both mixtures lie between
them (\cref{tab:fourqa}). QASPER TI50 reaches 42.97 F1, above
all-image at 35.46 but below all-text at 45.69, saving 16.13\% of
input relative to text. Its paired F1 difference is -2.73 points
[\(-5.56\), 0.05]. QuALITY TI50 reaches 71.00\% accuracy, versus
74.00\% for all-text and 62.00\% for all-image, saving 10.69\% of
input relative to text. Its accuracy difference is -3.00 percentage
points [\(-9.00\), 3.00]. These are trade-offs with lower cost and
lower mean scores, not established quality preservation. The two
MuSiQue mixtures lose 9.41 and 8.03 F1 points relative to text,
with both paired intervals below zero, providing clearer evidence of
quality loss on that task.

On these \emph{unextended contexts}, mixing mainly trades quality
against cost rather than reproducing HotpotQA's advantage over both
endpoints. This does not rule out cross-task mixed-layout benefits:
original-length comparisons do not test whether representations change
their relative performance as the same task's memory bank grows.
\Cref{sec:growthmain} tests that condition. Sampling, length groups
and complete paired results appear in \cref{sec:fourqa-details}.

\subsection{Cross-task mixed-layout gains in long memory}
\label{sec:growthmain}
Controlled QASPER growth shows that improving both F1 and input cost
relative to text through mixing is not limited to HotpotQA. The study
uses MiniCPM-V-4.5 and fixes 187 QASPER development papers with
447 questions, appending nested training-set background under source-only
rules to construct nominal source lengths of 8k, 16k, 24k and 32k tokens.
The complete target document always comes first. All four layouts
receive identical complete content and generate answers in one request.
Layouts and generation settings are fixed before inference, without
question- or evidence-label-based representation selection. The study
reuses a subset of the preceding cohort, not an independent-source
confirmation.

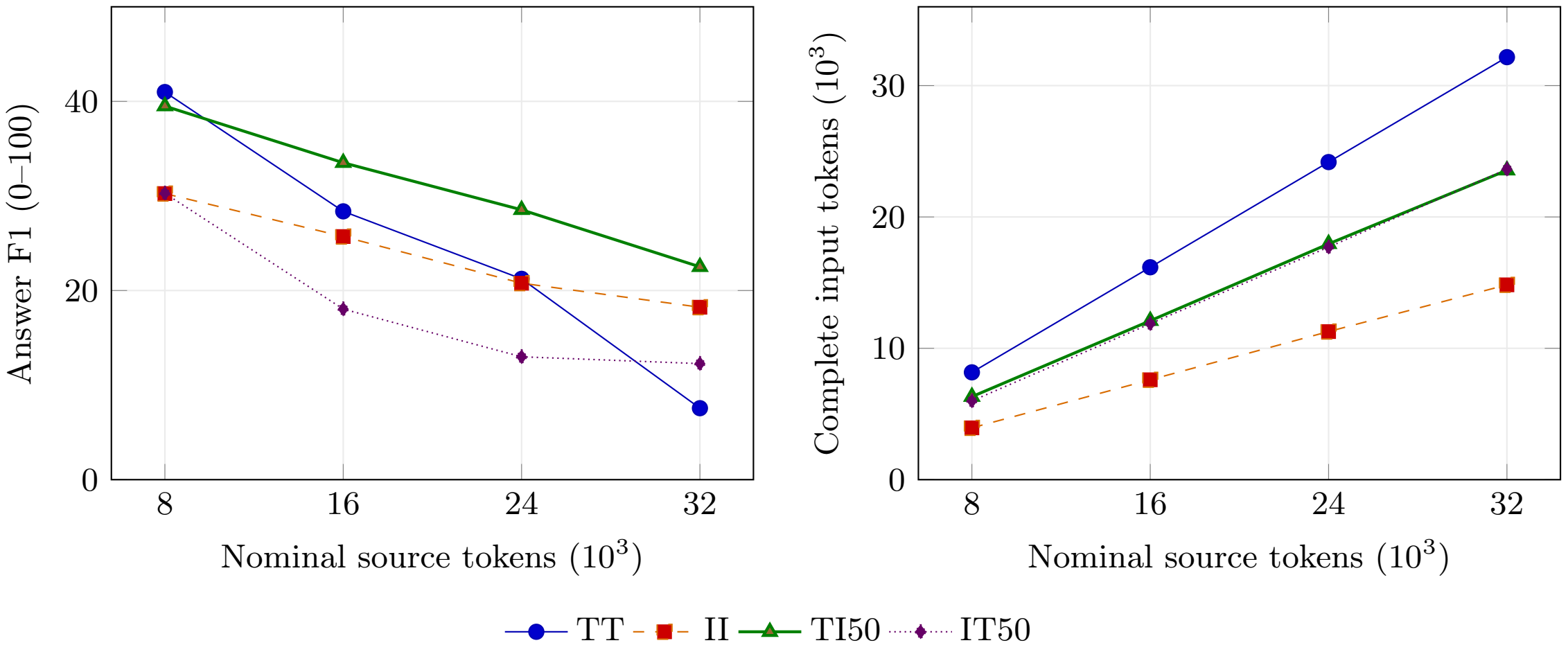
\begin{figure*}[t]
\centering\begin{tikzpicture}
\begin{groupplot}[group style={group size=2 by 1,horizontal sep=0.62in},width=0.43\textwidth,height=2.4in,grid=major,grid style={black!8},tick label style={font=\small},label style={font=\small},scaled ticks=false,legend columns=4,legend style={font=\small,draw=none},xlabel={Nominal source tokens ($10^3$)},xtick={8,16,24,32}]
\nextgroupplot[ymin=0,ymax=50,ylabel={Answer F1 (0--100)},legend to name=vElevenQasper]
\addplot+[blue!70!black,mark=*] coordinates {(8,40.985037775) (16,28.371008875) (24,21.234613714) (32,7.557239595)};
\addlegendentry{TT}
\addplot+[orange!85!black,mark=square*,dashed] coordinates {(8,30.249182404) (16,25.705965126) (24,20.773943112) (32,18.233216391)};
\addlegendentry{II}
\addplot+[green!50!black,mark=triangle*,thick] coordinates {(8,39.498582705) (16,33.510295649) (24,28.533813647) (32,22.503649121)};
\addlegendentry{TI50}
\addplot+[violet!80!black,mark=diamond*,densely dotted] coordinates {(8,30.277735066) (16,18.038142276) (24,12.991583558) (32,12.270444460)};
\addlegendentry{IT50}
\nextgroupplot[ymin=0,ymax=36,ylabel={Complete input tokens ($10^3$)}]
\addplot+[blue!70!black,mark=*] coordinates {(8,8.170140940) (16,16.169514541) (24,24.177568233) (32,32.164975391)};
\addplot+[orange!85!black,mark=square*,dashed] coordinates {(8,3.944400447) (16,7.604203579) (24,11.274646532) (32,14.831586130)};
\addplot+[green!50!black,mark=triangle*,thick] coordinates {(8,6.318592841) (16,12.097272931) (24,17.950834452) (32,23.553872483)};
\addplot+[violet!80!black,mark=diamond*,densely dotted] coordinates {(8,5.994541387) (16,11.872469799) (24,17.704756152) (32,23.639035794)};
\end{groupplot}\end{tikzpicture}
\par\smallskip\pgfplotslegendfromname{vElevenQasper}
\caption{\textbf{QASPER: mixed-layout quality and cost benefits in long
memory.} Identical targets and progressively nested background enter
TT, II, TI50 and IT50. Left: source-macro answer F1. Right: complete
native input positions, not nominal construction lengths. TI50 keeps
front pages as text and converts back pages to images. Lines connect
measured conditions; paired intervals for the long-condition average
are given in the text. This reused, target-first cohort differs from
natural-length quartile groups and is neither independent confirmation
nor an equal-input-cost comparison.}
\label{fig:qasper-growth-main}
\end{figure*}

\paragraph{A mixed layout exceeds both endpoints.}
TI50 keeps the first half of pages as text and converts the second
half to images. At 24k, it reaches 28.53 F1 versus 21.23 for TT
and 20.77 for II; at 32k, the respective means are 22.50, 7.56
and 18.23. Weighting these two conditions equally, TI50 exceeds TT
by 11.12 percentage points [8.26, 13.85] and II by 6.02 points
[3.10, 9.29], saving 26.34\% of complete input relative to TT
but still costing more than II. This is not merely quality recovery
relative to all-image: the mixed operating point also scores higher
and uses less input than all-text. Like HotpotQA's fixed-mixture
result, it is a benefit from \emph{joint input} on another task,
not an oracle choosing between separately generated text and image
answers.

\paragraph{Benefits depend on length and layout.}
At 8k, TT still has the highest mean QASPER F1, contrasting with
TI50's advantage at the longer conditions above. IT50 also converts
half the pages to images but does not achieve the same benefit,
showing that which pages remain text matters beyond image fraction.
The target document is placed first and TI50 keeps front pages as
text, so its advantage does not yet generalize to arbitrary evidence
positions. Absolute F1 remains low at long lengths: mixing improves
relative performance without eliminating the difficulty of long-memory QA.

QuALITY further shows that mixed-layout advantages do not necessarily
grow with memory length. Under a uniform post-hoc answer parser, TI50
has a higher mean than both endpoints at 16k, but II has higher means
at 24k and 32k. This is supplementary evidence only. Answer-parsing
and output-cap effects are described in
Appendix~\ref{sec:quality-scoring-details}, with full settings and
statistics in Appendix~\ref{sec:fixedgrowth}.

Separately reported frozen-Router transfer studies also achieve higher
task scores and less complete input than all-text on SQuAD and
MS MARCO at 32k, but do not consistently exceed all-image
(\cref{sec:transfer}). MiniCPM's mixed-layout benefits thus extend
beyond HotpotQA; whether they arise, and whether they exceed both
endpoints, still depends on task, memory length and layout.

\section{RQ2: Calibrating Representation Selection}
Fixed-layout performance varies with model and memory length. We now
test whether one offline calibration can use these trade-offs on new
memory banks without access to future questions. Here the Router
implements representation selection; it is not a prerequisite for
mixed-layout benefits.

\subsection{Calibration and freezing}
We compare candidate representations and select a rule on 100 calibration
banks, then freeze it before processing 100 new validation banks.
Calibration may use development-question scores; deployment selects
from the source memory alone, without validation questions or answers.
MiniCPM selects a length rule that moves from TT to R050 to R075 as
source token count increases. Answering-model weights remain unchanged,
the representation does not adapt to future questions, and memory is
retained in full.

\subsection{Independent validation and simple baselines}
On new validation banks, the MiniCPM Router reaches 57.12 F1, above
TT at 45.87 and II at 47.85. Its paired gain over TT is 11.25 points
[7.03, 15.32], with 39.87\% less complete input (\cref{tab:primary}).
Input cost remains higher than II. A frozen rule can therefore exploit
representation differences on new banks, although the aggregate gain
includes both all-text and mixed conditions.

Simpler policies achieve similar scores (\cref{tab:endpoint}). The
calibration-selected fixed R075 reaches 55.52 F1. Router exceeds it
by 1.60 points [-2.46, 5.60], but uses 29.37\% more complete input.
A length rule switching only between TT and II reaches
\EndpointFOne{} F1; Router exceeds it by \EndpointDelta{} points
[\EndpointLo{}, \EndpointHi{}] with \EndpointExtra{}\% more input.
The latter is a control added after the primary results were known
and fitted only on the original calibration set. Benefits from mixed
representations do not establish a consistent advantage for the current
Router over simple selection rules.

A separate multi-question study uses 40 banks, with one representation
fixed at each bank/length and shared by three questions. Router reaches
56.68 F1, gaining 9.08 points over TT with 37.04\% less complete
input; it also outperforms the fixed R050 control added later on the
same cohort. This supports reuse of a storage-time representation
across questions, not a benefit on every question. Full comparisons
and paired statistics appear in \cref{sec:reuse}; these results are
not pooled with the 100-bank study above.

\subsection{Scope of applicability}
\paragraph{Different models can select different representations.}
In the Qwen3-VL-8B study in \cref{sec:qwen-full}, calibration on
100 banks selects a rule that switches only between TT and II. It
reaches 45.41 validation F1, gaining 12.69 points over TT with 18.14\%
less complete input. Its gain over fixed II is 2.95 points [0.81, 5.16],
but becomes inconclusive after excluding banks with capped outputs.
This is an endpoint-selection gain, not a mixed-layout gain; neither
does it rule out mixtures that the rule did not select. Full settings
and results appear in
\cref{sec:qwen-full-details,tab:qwen-full-main,tab:qwen-full-cap}.
The optimal fractions outside the four lengths and seven tested
candidate layouts remain undetermined.

\paragraph{Cross-task reuse offers conditional benefits.}
\label{sec:qualityroutermain}
We apply the frozen MiniCPM rule to controlled-growth QuALITY memory
without refitting on the new task. At 24k/32k, accuracy under explicit
answer parsing is 41.94\%/37.63\%, above TT, with 22.47\%/22.78\%
less complete input; II still has higher mean scores. The changed
length feature, 32k falling outside the original calibration range,
post-hoc parsing of baselines, and capped TT outputs limit interpretation
(\cref{sec:qualityrouterappendix}). This supports conditional benefits
relative to all-text, not proof of selecting the best layout.

\paragraph{From controlled growth to original long contexts.}
\label{sec:natural}
Unlike the controlled QuALITY growth above, LongBench v2
\cite{bai2024longbench2} directly uses 93 complete contexts without
length augmentation, truncation or target-document hints. MiniCPM's
thresholds remain unchanged, but raw context length replaces the
length feature, adapting the input contract. Forty sources fail the
character-rendering check and fall back to TT under a prespecified
rule. Router gains 12.90 accuracy percentage points over TT with
21.64\% less complete input, but does not establish an advantage over
the TT/II rule. With the same fallback, retrospective fixed II/R075
controls have higher means and lower costs. Interpretation remains
limited by rendering coverage and the short-answer generation profile;
the common renderable subset and full-source fallback comparisons
appear in \cref{sec:sensitivityappendix}.

Overall, fixed rules can retain benefits over all-text on some new
tasks, but cross-task reuse does not guarantee the best layout. These
cost comparisons measure complete input length, not actual runtime
benefits.

\section{Related Work}
Optical context methods motivate compact visual sequences
\cite{deepseekocr2025,yu2025minicpm}, while OCR-Memory studies optical
localization and recovery for memory access \cite{ocrmemory2026}.
Text recovery and question answering need not agree
\cite{lee2025bad,liang2026visual}. Our empirical target is downstream
quality with fixed content, model-specific accounting and explicit
failure coverage.

Visual Text Compression as Measure Transport \cite{tang2026transport}
uses synthetic probes without downstream labels and routes between
text and visual paths. Our cost--quality comparisons agree with its
finding that compression ratio alone does not predict downstream utility.
We study joint text--image layouts with complete inclusion and plans
fixed before future questions; its coverage feature uses question--segment
BM25 relevance. Our calibration uses development labels, but deployment
selection precedes the future question. SEER \cite{xu2026seer} learns
query-conditioned visual selection and original-text retrieval through
supervised tool trajectories. FocusVTC \cite{zhong2026focusvtc} learns
question-conditioned resolution enhancement through localization SFT
and policy optimization. These methods use different information,
training or query-time actions; their reported scores are not matched
baselines here. We claim neither the first text/visual router nor
performance superiority over these systems.

Prompt compression can modify content \cite{jiang2023llmlingua}, and
model routing can change the answering model \cite{ong2024routellm}.
Holding both fixed isolates representation as the experimental variable.
Evidence position can affect model performance \cite{liu2024lost}.
Our main calibration and validation comparisons use a fixed paragraph
order; the length and fraction sweeps in \cref{fig:quality} use three
order repetitions, aggregated within each memory bank first.

\section{Discussion and Limits}
\paragraph{The value of mixed representations.}
In the MiniCPM HotpotQA primary study, fixed R075 exceeds all-text
and all-image in answer F1. In the same model's controlled QASPER
growth study, TI50 also achieves this advantage at 24k/32k. Both use
less complete input than all-text, but cost more than all-image.
Mixed memory therefore does more than substitute images for text to
save input: under particular conditions, it can achieve higher answer
scores than either uniform representation. This is a conditional
quality--cost benefit, not dominance over both endpoints on every
dimension.

\paragraph{Conditions for benefit.}
Qwen3-VL-8B's preferred endpoint changes with length, but mixing has
not shown a consistent advantage over the better endpoint. The tested
Qwen27B, Nemotron and Gemma ranges likewise do not show consistent
benefits from optical conversion (\cref{tab:longmatrix}). Longer
memory or more images do not necessarily yield higher scores. The
experiments include historical source reuse, fixed evidence positions
and character-renderability screening. In particular, QASPER places
the target document first, while TI50 keeps the front half as text.
The results therefore do not directly generalize to arbitrary content
and evidence positions. Cross-model comparisons jointly vary tokenizers,
visual processing and execution profiles, and do not isolate a single
compression mechanism as the cause of benefit.

\paragraph{The role and limits of the Router.}
One-time calibration provides an executable way to choose a representation
before future questions arrive. MiniCPM's selected length rule uses
text and mixed layouts; Qwen3-VL-8B's rule switches only between the
two endpoints. Simple fixed mixtures and endpoint-selection rules
remain competitive, and the current Router has not established a
consistent additional benefit over them. The evidence supports using
calibration to guide representation choice, not the necessity of
complex routing for mixed-layout gains or an established extra benefit
from content-aware features.

\paragraph{Input savings are not runtime speedups.}
Fewer complete input tokens do not imply less compute or shorter runtime.
Repeated timing shows no consistent query speedup, and adding measured
preparation costs yields no total-time advantage. Native preprocessing,
visual computation and framework overhead can offset language-model
savings. This finding concerns the measured path without cross-question
KV or visual caching; whether cache reuse changes it requires separate
measurement. Full timings and scope are given in \cref{tab:runtime}
and the accompanying text.

\section{Conclusion}
\system studies how to represent complete memory before future
questions are known. Joint text-image input can offer useful operating
points: MiniCPM's calibration-selected fixed mixture and the mixed
layout in controlled QASPER growth improve answer F1 over both uniform
endpoints while reducing complete input cost relative to text.
Qwen3-VL-8B exhibits a different benefit: a length-dependent text/image
crossover supports conditional endpoint selection. Qwen3.8-27B,
Nemotron and Gemma delimit generality, with no established consistent
mixed-layout advantage in their tested ranges. No representation is
preferable under all conditions.

The practical implication is to calibrate representation for the
target model and workload rather than equating compression with
unchanged answer quality. Simple fixed mixtures and length rules remain
competitive with more flexible selection. Complete input savings,
quality under task metrics and measured execution cost must be reported
separately.

% Intentionally empty.

\FloatBarrier
\bibliographystyle{plain}
\bibliography{paper/references,paper/references-a/references,paper/references-b/references,paper/references-c/references,paper/materials-c/references,paper/materials-a/references}
\clearpage\onecolumn\appendix
\section*{Supplementary Material}
Appendix A gives experimental definitions and statistical methods;
B provides complete model and length results; C compares cross-task
representations and frozen-policy transfer; D reports supplementary
controls and execution costs.
\section{Experimental and statistical details}
\label{app:methods}
\subsection{Study samples and comparison units}
\label{sec:studyinventory}
We compare mixed layouts with all-text/all-image, the two endpoints across lengths,
and calibrated selection with fixed or likewise calibrated controls to address representation gains, length dependence, and selection strategies.
\Cref{tab:studies} distinguishes source counts from statistical grouping: repeated questions, lengths, and layouts from the same source unit remain paired;
source units linked by shared background are grouped into connected components. Source counts are not added across studies, and reused outputs do not add independent samples.
\begin{table}[H]
\centering\footnotesize\setlength{\tabcolsep}{4pt}
\begin{tabular}{@{}p{.21\textwidth}p{.33\textwidth}p{.40\textwidth}@{}}\toprule
Study & Source counts and grouping & Key construction \\\midrule
Four-model primary study & 100 calibration banks; 100 new validation banks & Seven layouts, 60/100/160/200 paragraphs \\
MiniCPM length sweep & 200 memory banks & Four fixed layouts compared at each length \\
MiniCPM ratio sweep & 200 memory banks & Image ratios compared at the same size \\
Shared-memory validation & 40 independent banks, three questions each & One storage plan per bank/length \\
Full Qwen8B study & 100 calibration banks; 100 historical validation banks & Seven layouts, 480--1600 paragraphs; historical banks and donors reused \\
Other models at long lengths & Original 100 validation banks & Extended to 1000 paragraphs; evidence remains in the first 200 \\
Natural QA & 200 QASPER papers; 200 MuSiQue banks; 100 QuALITY articles & MuSiQue background links form 50 components; no Router fitting \\
Controlled growth & QASPER: 187 papers/69 components; QuALITY: 93 articles/24 components & Reused source units, target first, nested background \\
LongBench v2 & All 93 tasks/86 components; common 53 tasks/49 components & Original contexts; 53 is a subset of 93 \\
Timing & Eight historical three-question banks & Three repeats, with no additional source units \\\bottomrule
\end{tabular}
\caption{Source counts and statistical grouping in the main studies. Length and ratio sweeps are reported separately, not pooled into a new independent cohort.
Failure denominators for cross-task transfer and Web experiments appear in \cref{app:naturalqa,sec:fourweb}.}
\label{tab:studies}
\end{table}

HotpotQA memory banks are constructed from the training set. Sampling and calibration splits use prespecified random seeds,
with source IDs and content hashes checked for separation between calibration and validation. The Qwen8B length extension retains historical banks and allows historical donor reuse;
it is not independent confirmation on previously unseen source units. Source relationships are summarized above.

\subsection{Models, prompts, and input configuration}
\label{sec:prompt}
In the main representation comparisons, all methods share the model, question, and generation configuration; complete source content enters a single request in order,
without cropping to fit the budget. The primary study places ten paragraphs on each 1024-pixel square page. Each model's processor determines the native visual position count;
counts and complete input costs are given in Section 3.2. Capacity checks retain complete native IDs and masks.
\begin{table}[H]
\centering\footnotesize
\begin{tabular}{@{}p{.17\textwidth}p{.38\textwidth}p{.40\textwidth}@{}}\toprule
Model & Checkpoint repository & Pinned revision \\\midrule
MiniCPM-V-4.5 & \path{openbmb/MiniCPM-V-4_5} & \path{daef484c35ec93210ec93c5e901f8f3e9b78ee34} \\
Qwen3.8-27B & \path{Qwen/Qwen3.8-27B} & \path{1d4bf0f2ff6012fd82039f2fa52739d0dd7c60c0} \\
Nemotron 3 Nano Omni & \path{nvidia/Nemotron-3-Nano-Omni-30B-A3B-Reasoning-BF16} & \path{e5e9932441de940c9a62185c870ea5bcd4cd24e2} \\
Gemma-4-12B-it & \path{google/gemma-4-12B-it} & \path{707f0a3b8a3c7ad586ed01e27eafbad8a27dd0f7} \\
 
Qwen3-VL-8B & \path{Qwen/Qwen3-VL-8B-Instruct} & \path{0c351dd01ed87e9c1b53cbc748cba10e6187ff3b} \\\bottomrule
\end{tabular}
\caption{Pinned checkpoints for the main models. Execution configurations at long lengths appear in \cref{sec:qwen-full-details,sec:long}.}
\label{tab:models}
\end{table}
The shared system instruction and official LongBench v2 direct-answer template are reproduced below; the document placeholder is replaced with the complete memory.

\noindent\begin{minipage}{\linewidth}
\paragraph{Shared system instruction (verbatim).}
\begin{Verbatim}[breaklines=true,fontsize=\small]
Answer the question using the supplied memory. Return only the short answer on one line, without explanation. Do not use external tools.
\end{Verbatim}
\paragraph{Official direct-answer user template (verbatim).}
\begin{Verbatim}[breaklines=true,fontsize=\small]
Please read the following text and answer the question below.

<text>
$DOC$
</text>

What is the correct answer to this question: $Q$
Choices:
(A) $C_A$
(B) $C_B$
(C) $C_C$
(D) $C_D$

Format your response as follows: "The correct answer is (insert answer here)".
\end{Verbatim}

\end{minipage}
LongBench v2 uses BF16/SDPA, greedy non-thinking generation, at most four slices, 40,960 total positions, and
256 output tokens. Scoring conventions appear in \cref{sec:metriccontracts}; input adaptations for other tasks are described with their experiments.

\subsection{Calibration objectives and features}
A fixed layout applies the same representation rule to every memory bank.
The calibration-selected fixed layout is chosen using calibration scores alone; the post-hoc best fixed layout is a reference constructed from evaluation scores, not a deployable policy.
The calibrated length rule and Ridge-7 are two candidate selector classes, from which calibration selects the final Router;
neither updates the answering model's weights. The calibrated length rule partitions source-token length into intervals and selects a layout for each,
minimizing mean routed F1 loss and preferring fewer intervals in a tie. The outer comparison of policy classes is described in \cref{sec:method}.

Ridge-7 uses fourteen features: seven layout indicators, $\log(1+N)$, $\log(1+T)$,
token shares in the front/back of the original source content, $R/T$, image-page count, and image-page fraction.
$N$ is the paragraph count; $T$ is the sum of model-tokenized paragraph IDs (PIDs), titles, and bodies before assignment;
$R$ is the sum of remaining source-text tokens and native visual positions, excluding the question, and is not the complete request cost.
All features depend only on the source memory and candidate representation, with standardization performed within each fold. For candidate layout $c$, the two-output target is
$[\mathrm{EM}(\mathrm{TT})-\mathrm{EM}(c),\mathrm{F1}(\mathrm{TT})-\mathrm{F1}(c)]$.
The inner Ridge fit minimizes two-output MSE on held-out rows; ties within $10^{-12}$ favor the larger regularization parameter $\alpha$.
At deployment, Ridge-7 selects by predicted F1 loss, anchoring TT at zero; ties favor lower $R$, then the frozen candidate order.

\subsection{Scoring and paired statistics}
\label{sec:uncertaintycomparisons}
\label{sec:metriccontracts}
Within each study, all methods use the same frozen scorer and reference answers. Answer EM compares normalized strings;
answer F1 compares token multisets, not paragraph labels. Common normalization lowercases text, removes ASCII punctuation and English articles,
and collapses whitespace; dataset-specific scoring definitions, special answers, and parsing rules appear in \cref{tab:metriccontracts}.
\begin{table}[H]
\centering\footnotesize\setlength{\tabcolsep}{4pt}
\begin{tabular}{@{}p{.14\textwidth}p{.40\textwidth}p{.41\textwidth}@{}}\toprule
Dataset & Metrics and references & Adaptation and aggregation \\\midrule
HotpotQA & Answer EM/F1; mismatched yes/no/noanswer yields zero F1 & Bank macro-average; full generated answers, without supporting-fact/joint scores \\
SQuAD 1.1 & Maximum EM/F1 over references separately; zero overlap yields zero F1 & MiniCPM: article macro-average; DeepSeek: first-line extraction, question mean, article clustering \\
QASPER & Maximum answer F1 over annotations, including extractive spans, free-form answers, Yes/No, and Unanswerable & Paper macro-average, not the official question mean; selected text-evidence subset only, without evidence retrieval scoring \\
MuSiQue & Maximum EM/F1 over answers and aliases; empty--empty F1 is one & Answerable subset, one question per bank; shared background changes only the clustering unit \\
QuALITY & Four-choice accuracy & Article macro-average; strict single-digit parsing and post-hoc explicit/option matching reported separately \\
MS MARCO QA & ROUGE-L ($\beta=1.2$), corpus BLEU-1; historical F1 is a custom diagnostic & Gold-unanswerable items excluded post hoc, model abstentions retained; see \cref{tab:msmarco-metrics} \\
LongBench v2 & Frozen official four-choice parser; unparseable answers scored incorrect & All-source and common-source results separate; generation budget adapted \\
Mind2Web & Step success requires the correct element and operation/value token-set F1 of one & Task-macro step success rate, not full-task success rate \\\bottomrule
\end{tabular}
\caption{Dataset scoring conventions. Each dataset retains its own definitions; this is not a unified leaderboard evaluation
\cite{yang2018hotpotqa,rajpurkar2016squad,dasigi2021qasper,trivedi2022musique,bajaj2018msmarco,pang2022quality,bai2024longbench2,deng2023mind2web}.}
\label{tab:metriccontracts}
\end{table}
The frozen official LongBench v2 parser first removes asterisks, then prioritizes parenthesized answers; unparseable answers are scored incorrect.
We retain its answer-parsing rules but use the generation settings in \cref{sec:prompt}.
Mind2Web action JSON contains exactly \texttt{element\_id/operation/value}, with CLICK/TYPE/SELECT operations;
action F1 is case-sensitive and whitespace-tokenized, without QA normalization. Action F1 remains computable without an eligible gold element,
but element and step success are zero; the full MindAct pipeline is not reproduced.
MS MARCO ROUGE-L maximizes precision and recall separately over references before combining them; BLEU aggregates corpus-wide counts.
Outputs reaching the cap remain scored. Historical DeepSeek SQuAD assigns empty--empty F1 of one, but no reference in the confirmation set is empty after normalization,
so this does not affect those results. Answer-format sensitivity and limits of semantic interpretation appear in \cref{sec:answerformat}.

\paragraph{Failures and coverage.}
Studies separately report results with failures scored zero, comparisons on commonly completed source units, or fallback to TT; denominators and handling rules appear in the corresponding table notes.
For example, \cref{sec:fourqa-details} retains rendering failures as zeros, \cref{sec:transfer} distinguishes commonly completed source units from all-source results,
and \cref{sec:sensitivityappendix} retains the prespecified all-text fallback. These conventions are not pooled; a failure scored zero does not imply completed inference, and unscheduled experiments are not assigned zero scores.

\paragraph{Result aggregation.}
The two main HotpotQA calibration-and-validation studies first average equally over their respective four lengths within each bank, then average across banks;
length and ratio sweeps are reported separately by their respective length or ratio conditions. Aggregation units for natural QA and transfer appear in the scoring table:
questions are generally averaged within source units before averaging across source units; DeepSeek question means and MS MARCO corpus metrics are noted separately.
Different datasets and cohorts are not pooled.

\paragraph{Paired intervals.}
Paired bootstrap resamples methods, questions, and lengths together within each source unit; overlapping backgrounds are resampled by connected component,
preserving source weights. Method differences are computed directly in paired samples \cite{dror2018testing}, not by subtracting two marginal intervals.
Comparisons involving the post-hoc best fixed layout reselect that reference within each resample; calibration-selected fixed layouts and the Router remain frozen.
Intervals are conditional on frozen policies and exclude recalibration uncertainty; unless stated otherwise for an experiment,
no correction is made for multiple comparisons or interim inspection. An interval spanning zero does not establish equivalence or non-inferiority,
and policy aliases with identical inputs do not constitute an equivalence test.

\section{Complete model and length results}
\label{app:primary}\label{app:longmemory}
\subsection{Four-model primary study and shared memory}
The four-model primary study compares representations at 60/100/160/200 paragraphs, using the same 100 validation banks at each length.
\Cref{tab:primary} summarizes the two endpoints and final Router; \cref{tab:fixed-layout-f1,tab:fixed-layout-input}
report F1 and complete input costs for all seven fixed layouts, respectively; \cref{tab:controls} compares the calibration-selected fixed layout with
the calibrated length rule and Ridge-7 selectors, marking the final Router. F1 is on a 0--100 scale, and costs include the complete native QA input.
\begin{table}[H]
\centering\small\setlength{\tabcolsep}{2pt}
\begin{tabular}{@{}lrrrrrr@{}}\toprule
Model & TT F1 & II F1 & Router F1 [95\% CI] & $\Delta$F1 vs. TT [95\% CI] & Savings (\%) & TT retention (\%) \\\midrule
MiniCPM-V-4.5 & 45.87 & 47.85 & 57.12 [50.80, 63.44] & 11.25 [7.03, 15.32] & 39.87 & 27.53 \\
Qwen3.8-27B & 80.49 & 74.13 & 80.49 [73.60, 86.98] & 0.00 [0.00, 0.00] & 0.00 & 97.49 \\
Nemotron 3 Nano Omni & 81.12 & 57.46 & 81.12 [74.61, 87.08] & 0.00 [0.00, 0.00] & 0.00 & 97.48 \\
Gemma-4-12B-it & 74.85 & 54.88 & 74.80 [67.78, 81.50] & -0.05 [-0.15, 0.00] & 0.16 & 95.27 \\
 
\bottomrule\end{tabular}
\caption{Validation summary across four lengths after calibration on 100 banks. F1 is averaged equally across the four lengths within each bank, then across 100 banks;
TT retention is $100\bar F_{\rm TT}(200)/\bar F_{\rm TT}(60)$.
Qwen27B/Nemotron always select TT; savings are computed from total complete input.}
\label{tab:primary}
\end{table}
\begin{table}[H]
\centering\small\setlength{\tabcolsep}{4pt}
\begin{tabular}{@{}lrrrrrrrr@{}}\toprule
Model & Paragraphs & TT & II & IT50 & TI50 & R025 & R050 & R075 \\
\midrule
MiniCPM-V-4.5 & 60 & 72.33 & 52.01 & 63.18 & 66.04 & 65.05 & 69.96 & 66.97 \\
MiniCPM-V-4.5 & 100 & 60.94 & 45.30 & 58.46 & 57.23 & 60.74 & 61.25 & 57.96 \\
MiniCPM-V-4.5 & 160 & 30.32 & 52.05 & 45.74 & 46.29 & 43.40 & 48.17 & 49.88 \\
MiniCPM-V-4.5 & 200 & 19.91 & 42.04 & 26.26 & 33.43 & 19.21 & 39.85 & 47.28 \\
\addlinespace
Qwen3.8-27B & 60 & 82.45 & 77.40 & 80.59 & 80.45 & 79.47 & 82.00 & 77.81 \\
Qwen3.8-27B & 100 & 79.24 & 74.93 & 75.96 & 81.61 & 77.99 & 78.16 & 76.69 \\
Qwen3.8-27B & 160 & 79.88 & 72.54 & 73.63 & 77.44 & 80.99 & 77.95 & 77.44 \\
Qwen3.8-27B & 200 & 80.38 & 71.64 & 77.76 & 81.70 & 77.45 & 80.15 & 78.07 \\
\addlinespace
Nemotron 3 Nano Omni & 60 & 82.69 & 61.87 & 75.20 & 74.36 & 80.29 & 78.19 & 71.33 \\
Nemotron 3 Nano Omni & 100 & 79.87 & 53.38 & 66.62 & 69.03 & 74.36 & 69.10 & 63.25 \\
Nemotron 3 Nano Omni & 160 & 81.29 & 59.20 & 66.49 & 65.46 & 76.74 & 73.11 & 65.47 \\
Nemotron 3 Nano Omni & 200 & 80.61 & 55.38 & 71.96 & 68.13 & 73.49 & 67.88 & 64.50 \\
\addlinespace
Gemma-4-12B-it & 60 & 76.59 & 61.49 & 68.29 & 65.89 & 69.11 & 68.39 & 65.43 \\
Gemma-4-12B-it & 100 & 73.52 & 53.70 & 69.09 & 59.47 & 68.60 & 63.92 & 61.32 \\
Gemma-4-12B-it & 160 & 76.34 & 52.41 & 65.68 & 57.60 & 70.84 & 63.96 & 57.57 \\
Gemma-4-12B-it & 200 & 72.96 & 51.93 & 61.72 & 57.01 & 68.33 & 59.60 & 58.75 \\
\bottomrule\end{tabular}

\caption{Mean F1 for all seven layouts. IT50/TI50 convert the front/back half of pages; actual image-page fractions for R025/R075
are 33.3/66.7\% at 60 paragraphs, 30/70\% at 100, and 25/75\% at 160/200; R050 is always 50\%.}
\label{tab:fixed-layout-f1}
\end{table}
\begin{table}[H]
\centering\small\setlength{\tabcolsep}{2pt}
\begin{tabular}{@{}lrrrrrrrrrr@{}}\toprule
Model & Paragraphs & TT & II & IT50 & TI50 & R025 & R050 & R075 & V/page & V/TT (\%) \\
\midrule
MiniCPM-V-4.5 & 60 & 7723 & 2084 & 4868 & 4939 & 5851 & 4883 & 3955 & 320 & 24.86 \\
MiniCPM-V-4.5 & 100 & 12788 & 3424 & 8065 & 8147 & 9949 & 8073 & 6196 & 320 & 25.02 \\
MiniCPM-V-4.5 & 160 & 20330 & 5440 & 12816 & 12948 & 16648 & 12922 & 9212 & 320 & 25.18 \\
MiniCPM-V-4.5 & 200 & 25436 & 6784 & 16042 & 16168 & 20774 & 16126 & 11441 & 320 & 25.16 \\
\addlinespace
Qwen3.8-27B & 60 & 7737 & 6233 & 6951 & 7018 & 7242 & 6962 & 6725 & 1024 & 79.41 \\
Qwen3.8-27B & 100 & 12811 & 10337 & 11534 & 11613 & 12038 & 11539 & 11040 & 1024 & 79.93 \\
Qwen3.8-27B & 160 & 20364 & 16493 & 18363 & 18492 & 19435 & 18464 & 17508 & 1024 & 80.46 \\
Qwen3.8-27B & 200 & 25478 & 20597 & 22976 & 23098 & 24258 & 23054 & 21810 & 1024 & 80.38 \\
\addlinespace
Nemotron 3 Nano Omni & 60 & 7704 & 6261 & 6948 & 7017 & 7231 & 6962 & 6734 & 1024 & 79.75 \\
Nemotron 3 Nano Omni & 100 & 12762 & 10386 & 11533 & 11614 & 12016 & 11539 & 11060 & 1024 & 80.24 \\
Nemotron 3 Nano Omni & 160 & 20283 & 16578 & 18366 & 18488 & 19398 & 18469 & 17551 & 1024 & 80.78 \\
Nemotron 3 Nano Omni & 200 & 25374 & 20706 & 22978 & 23093 & 24207 & 23053 & 21864 & 1024 & 80.71 \\
\addlinespace
Gemma-4-12B-it & 60 & 7595 & 3262 & 5396 & 5461 & 6156 & 5405 & 4698 & 529 & 41.79 \\
Gemma-4-12B-it & 100 & 12579 & 5386 & 8944 & 9020 & 10389 & 8947 & 7506 & 529 & 42.05 \\
Gemma-4-12B-it & 160 & 19993 & 8572 & 14223 & 14342 & 17178 & 14320 & 11475 & 529 & 42.33 \\
Gemma-4-12B-it & 200 & 25010 & 10696 & 17796 & 17909 & 21431 & 17863 & 14265 & 529 & 42.30 \\
\bottomrule\end{tabular}

\caption{Mean complete native input positions under the same conditions, including instructions, questions, and visual positions, rounded to integers.
V/page is the visual positions per II page; V/TT is $100\sum_b V_b^{\rm II}/\sum_b C_b^{\rm TT}$,
computed from unrounded records, not the complete II/TT cost ratio. Position counts across models do not imply equal computation.}
\label{tab:fixed-layout-input}
\end{table}
\begin{table}[H]
\centering\small\setlength{\tabcolsep}{4pt}
\begin{tabular}{@{}llrrr@{}}\toprule
Model & Selection method & Macro F1 & \shortstack{Input savings\\vs. TT (\%)} & \shortstack{$\Delta$F1 vs. fixed layout\\{[95\% CI]}} \\\midrule
MiniCPM-V-4.5 & Fixed layout: R075 & 55.52 & 53.52 & Reference \\
MiniCPM-V-4.5 & Calibrated length rule$^\dagger$ & 57.12 & 39.87 & 1.60 [-2.46, 5.60] \\
MiniCPM-V-4.5 & Ridge-7 selector & 56.52 & 45.56 & 1.00 [-2.29, 4.43] \\
\midrule
Qwen3.8-27B & Fixed layout: TT & 80.49 & 0.00 & Reference \\
Qwen3.8-27B & Calibrated length rule$^\dagger$ & 80.49 & 0.00 & 0.00 [0.00, 0.00] \\
Qwen3.8-27B & Ridge-7 selector & 80.49 & 0.00 & 0.00 [0.00, 0.00] \\
\midrule
Nemotron 3 Nano Omni & Fixed layout: TT & 81.12 & 0.00 & Reference \\
Nemotron 3 Nano Omni & Calibrated length rule$^\dagger$ & 81.12 & 0.00 & 0.00 [0.00, 0.00] \\
Nemotron 3 Nano Omni & Ridge-7 selector & 81.12 & 0.00 & 0.00 [0.00, 0.00] \\
\midrule
Gemma-4-12B-it & Fixed layout: TT & 74.85 & 0.00 & Reference \\
Gemma-4-12B-it & Calibrated length rule & 74.85 & 0.00 & 0.00 [0.00, 0.00] \\
Gemma-4-12B-it & Ridge-7 selector$^\dagger$ & 74.80 & 0.16 & -0.05 [-0.15, 0.00] \\
 
\bottomrule\end{tabular}
\caption{Validation results for representation selection. The fixed layout is selected on the calibration set and then used for every memory bank;
the calibrated length rule and Ridge-7 select a layout per bank.
$^\dagger$ marks the final Router selected between these two selector classes during calibration.
Ridge-7 uses features including length, page assignment, and cost to choose among seven candidate layouts, without updating the answering model's weights.
All methods are frozen before validation. Input savings are relative to TT; F1 differences are relative to the same model's calibration-selected fixed layout.}
\label{tab:controls}
\end{table}
The MiniCPM TT/II length control allows only the two endpoints, using the same grouped folds and policy-family search,
fitted only on the original calibration set, with a switching threshold of 13,254 source tokens.
This retrospective control was added after the primary results were known to compare with the seven-candidate Router; it is not independent prospective validation.

\paragraph{MiniCPM: one plan for three questions.}\label{sec:reuse}
A separate set contains 40 source-disjoint banks, each with three complete target contexts/questions; each bank/size shares the originally frozen plan.
Results are aggregated by bank, keeping questions and lengths within the same bank paired; statistical methods appear in \cref{sec:uncertaintycomparisons}.
\begin{table}[H]
\centering\small
\begin{tabular}{@{}lrrrrr@{}}\toprule
Policy & Macro F1 & 95\% bank CI & EM & Complete input tokens & Savings (\%) \\\midrule
TT & 47.60 & [42.85, 52.55] & 38.54 & 16,029.13 & 0.00 \\
Fixed R075 & 51.41 & [45.13, 57.55] & 41.25 & 7,558.39 & 52.85 \\
Router & 56.68 & [51.10, 62.25] & 46.25 & 10,091.46 & 37.04 \\
 
\bottomrule\end{tabular}
\caption{Independent MiniCPM shared-memory validation, with equal weight for four sizes. R075 denotes the nominal image-page fraction, not the token fraction.}
\label{tab:reuse}
\end{table}
Router--TT is +9.08 [6.10,12.15] points, and Router--R075 is +5.27 [2.24,8.41];
Router--R075 in the original 100-bank primary study is +1.60 [-2.46,5.60], and the two studies are reported separately.
In this shared-memory validation, R075 saves more input (52.85\% vs. 37.04\%).
The supplementary fixed R050 scores \RFiftyFOne{} F1; Router is \RFiftyDelta{} points higher
[\RFiftyLo{},\RFiftyHi{}] and uses \RFiftySaving{}\% less complete input.
This control reuses the same 40 banks to compare quality and actual input cost for identical content.
All evaluation conditions are included in the summary, including one answer that reached the output cap.

\subsection{Qwen3-VL-8B: complete layouts and representation selection}
\label{sec:qwen-full-details}
\paragraph{Comparison setup.}
We retain the 100 calibration banks and 100 validation banks, preserving each bank's original 200 paragraphs,
and append donors by source hash and round-robin rules to reach 480, 800, 1280, and 1600 paragraphs.
Banks are separated by source ID, normalized title, and body keys; some added content reuses historical donors.
Evidence remains in the first 200 paragraphs, without randomized repositioning during extension.
All four lengths pass capacity checks and are frozen before QA; all layouts use identical complete content.
Input configuration follows the primary-study settings in \cref{sec:prompt}, with greedy generation of at most 256 new tokens;
aggregation and paired statistics appear in \cref{sec:uncertaintycomparisons}.

\paragraph{Layouts and selection methods.}
\Cref{tab:qwen-full-methods} separates fixed layouts, selection methods, and calibration sample sizes.
Calibration selects II as the fixed-layout baseline; after calibration on 100 banks, the final Router uses the calibrated length rule:
TT for source-text length $T<101,449$, otherwise II.
$T$ includes source-paragraph IDs, titles, and bodies, not the complete request's input-token count.
This selects between TT/II endpoints as memory length changes, rather than mixing text and images within one input.
Ridge-7 allows seven candidate layouts and serves here as a separate selector control.
\begin{table}[H]
\centering\small\setlength{\tabcolsep}{4pt}
\begin{tabular}{@{}lrrrr@{}}\toprule
Layout or selector & F1 & $\Delta$ vs. TT [95\% CI] & $\Delta$ vs. II [95\% CI] & Savings (\%) \\\midrule
\multicolumn{5}{@{}l}{\textbf{A. Fixed layouts}} \\
TT & 32.73 & Reference & -9.74 [-15.15, -4.42] & 0.00 \\
II & 42.47 & +9.74 [+4.42, +15.15] & Reference & 20.91 \\
IT50 & 37.07 & +4.34 [+0.42, +8.34] & -5.39 [-10.57, -0.29] & 10.39 \\
TI50 & 36.38 & +3.65 [-0.39, +7.65] & -6.09 [-10.14, -2.23] & 10.52 \\
R025 & 33.89 & +1.16 [-1.87, +4.24] & -8.58 [-13.51, -3.80] & 5.24 \\
R050 & 34.94 & +2.21 [-1.20, +5.59] & -7.52 [-12.27, -2.97] & 10.45 \\
R075 & 42.89 & +10.16 [+5.06, +15.34] & +0.43 [-3.85, +4.71] & 15.69 \\
\midrule
\multicolumn{5}{@{}l}{\textbf{B. Representation selection (100 calibration banks)}} \\
Calibrated length rule$^\dagger$ & 45.41 & +12.69 [+8.14, +17.35] & +2.95 [+0.81, +5.16] & 18.14 \\
Ridge-7 selector & 44.29 & +11.56 [+6.55, +16.84] & +1.82 [+0.29, +3.49] & 19.49 \\
\midrule
\multicolumn{5}{@{}l}{\textbf{C. Calibration sample size (banks and selected method)}} \\
30 banks: calibrated length rule & 43.36 & +10.63 [+6.77, +14.54] & +0.89 [-3.56, +5.14] & 12.62 \\
60 banks: Ridge-7 & 45.49 & +12.77 [+8.22, +17.39] & +3.03 [+0.92, +5.17] & 18.43 \\
100 banks: calibrated length rule & 45.41 & +12.69 [+8.14, +17.35] & +2.95 [+0.81, +5.16] & 18.14 \\
\bottomrule\end{tabular}

\caption{Qwen3-VL-8B layout and representation-selection results. F1 and differences are reported on a percentage scale;
savings are relative to TT complete input tokens. $\dagger$ marks the final Router selected during calibration and frozen before validation.
Part C compares calibration memory-bank counts; the 100-bank row repeats Part B,
and smaller budgets use nested subsets of the same calibration set, sharing existing QA labels.}
\label{tab:qwen-full-main}\label{tab:qwen-full-methods}
\end{table}
Calibration on 30, 60, and 100 banks selects the calibrated length rule, Ridge-7, and the calibrated length rule, respectively; each sample size is recalibrated,
so the 60-bank Ridge-7 and the 100-bank version in Part B are not the same fitted selector.
The F1 difference between the final 60-bank and 100-bank policies is +0.08 [-0.66,0.83] points.

\Cref{tab:qwen-full-length} reports all-text, all-image, and Router results by memory length;
corresponding scores and input costs for all seven fixed layouts appear in \cref{tab:qwen-full-matrix}.
\begin{table}[H]
\centering\small\setlength{\tabcolsep}{4pt}
\begin{tabular}{@{}rrrrrrrr@{}}\toprule
Paragraphs & TT input & TT F1 & II F1 & II--TT [95\% CI] & Router F1 & Router input & \shortstack{TT F1 retention\\(vs. 480 paragraphs, \%)} \\\midrule
480 & 63,152 & 59.36 & 47.63 & -11.74 [-20.44, -3.27] & 59.36 & 63,152 & 100.00 \\
800 & 104,989 & 38.99 & 47.36 & +8.37 [+0.27, +16.63] & 47.42 & 83,269 & 65.67 \\
1280 & 166,006 & 20.90 & 38.94 & +18.03 [+9.28, +26.97] & 38.94 & 131,399 & 35.21 \\
1600 & 205,872 & 11.66 & 35.94 & +24.28 [+15.76, +33.02] & 35.94 & 164,231 & 19.64 \\
\bottomrule\end{tabular}

\caption{Length-specific results for the same 100 validation banks. Input columns report mean complete input tokens;
TT F1 retention is the TT mean at that length divided by its mean at 480 paragraphs.}
\label{tab:qwen-full-length}
\end{table}
\begin{table}[H]
\centering\small\setlength{\tabcolsep}{5pt}
\begin{tabular}{@{}rlrrrr@{}}\toprule
Paragraphs & Layout & F1 & EM & Complete input tokens & Capped answers / 100 \\\midrule
480 & TT & 59.36 & 51.00 & 63,152 & 0 \\
480 & II & 47.63 & 41.00 & 49,319 & 1 \\
480 & IT50 & 49.32 & 40.00 & 56,250 & 0 \\
480 & TI50 & 48.96 & 39.00 & 56,222 & 0 \\
480 & R025 & 54.14 & 43.00 & 59,639 & 0 \\
480 & R050 & 51.18 & 40.00 & 56,188 & 0 \\
480 & R075 & 55.35 & 46.00 & 52,808 & 0 \\
800 & TT & 38.99 & 29.00 & 104,989 & 1 \\
800 & II & 47.36 & 37.00 & 82,151 & 1 \\
800 & IT50 & 47.49 & 38.00 & 93,601 & 1 \\
800 & TI50 & 42.57 & 33.00 & 93,539 & 1 \\
800 & R025 & 46.24 & 37.00 & 99,187 & 3 \\
800 & R050 & 46.39 & 35.00 & 93,509 & 3 \\
800 & R075 & 48.81 & 40.00 & 87,849 & 0 \\
1280 & TT & 20.90 & 13.00 & 166,006 & 5 \\
1280 & II & 38.94 & 30.00 & 131,399 & 0 \\
1280 & IT50 & 26.41 & 16.00 & 148,805 & 3 \\
1280 & TI50 & 32.44 & 22.00 & 148,600 & 2 \\
1280 & R025 & 17.65 & 9.00 & 157,393 & 7 \\
1280 & R050 & 24.25 & 14.00 & 148,697 & 5 \\
1280 & R075 & 39.46 & 30.00 & 139,972 & 3 \\
1600 & TT & 11.66 & 5.00 & 205,872 & 5 \\
1600 & II & 35.94 & 25.00 & 164,231 & 0 \\
1600 & IT50 & 25.07 & 18.00 & 185,235 & 10 \\
1600 & TI50 & 21.54 & 13.00 & 184,868 & 5 \\
1600 & R025 & 17.52 & 11.00 & 195,500 & 5 \\
1600 & R050 & 17.95 & 10.00 & 185,191 & 8 \\
1600 & R075 & 27.95 & 20.00 & 174,637 & 2 \\
\bottomrule\end{tabular}

\caption{Complete results for seven layouts at four lengths; every row uses the same 100 validation banks.
F1 and EM are percentage-scale means; input is mean complete input tokens. Each image produces 1024 native visual positions.
Scores include answers reaching the output cap.}
\label{tab:qwen-full-matrix}
\end{table}
\paragraph{Output-cap sensitivity.}
To examine the effect of limited output length, we also consider the 67 banks for which no candidate reaches the cap at any of the four lengths,
keeping the original frozen Router unchanged. \Cref{tab:qwen-full-cap} reports both the full sample and this subset:
Router's mean differences from TT are +12.69 and +11.68 points, respectively;
its difference from II changes from +2.95 [0.81,5.16] to +1.35 [-1.06,3.83] points.
The difference from II narrows in this check and its interval includes zero; subset results do not replace the primary results on all 100 banks.
\begin{table}[H]
\centering\small\setlength{\tabcolsep}{5pt}
\begin{tabular}{@{}lrrrr@{}}\toprule
Sample & Memory banks & Router F1 & $\Delta$ vs. TT [95\% CI] & $\Delta$ vs. II [95\% CI] \\\midrule
All memory banks & 100 & 45.41 & +12.69 [+8.14, +17.35] & +2.95 [+0.81, +5.16] \\
Excluding output-capped banks & 67 & 48.49 & +11.68 [+6.23, +16.94] & +1.35 [-1.06, +3.83] \\
\bottomrule\end{tabular}

\caption{Output-length-cap sensitivity analysis, comparing all 100 memory banks with the common 67-bank subset;
no candidate layout reaches the generation cap at any of the four tested lengths in this subset.}
\label{tab:qwen-full-cap}
\end{table}

\subsection{Long-memory results for other models}
\label{sec:long}\label{sec:qwen27appendix}
\paragraph{Comparison setup.}
This section extends the same 100 validation memory banks to 1,000 paragraphs and compares TT, II, R050, and R075.
Added paragraphs provide background; relevant evidence remains in the first 200 paragraphs, and these banks are repeatedly evaluated across lengths.
Unlike Qwen8B above, calibrated at 480--1600 paragraphs, this section retains the selection rules frozen in the 60/100/160/200-paragraph study,
without recalibration at extended lengths. All three models' Routers select TT and are therefore listed together with TT.
To accommodate longer inputs, total budgets are set to 262,144 for Qwen27B/Gemma and 131,072 for Nemotron,
each reserving 256 output tokens; these results are separate from capacity evaluation under the original 40,960 total budget.
\begin{table}[H]
\centering\small\setlength{\tabcolsep}{10pt}
\begin{tabular}{@{}lrrrrr@{}}\toprule
Model & Paragraphs & TT / Router & II & R050 & R075 \\\midrule
Qwen3.8-27B & 200 & 80.38 & 71.64 & 80.15 & 78.07 \\
Qwen3.8-27B & 300 & 76.38 & 72.64 & 78.95 & 77.57 \\
Qwen3.8-27B & 400 & 78.88 & 70.97 & 81.15 & 76.52 \\
Qwen3.8-27B$^{\dagger}$ & 600 & 80.38 & 71.30 & 79.29 & 76.32 \\
Qwen3.8-27B$^{\dagger}$ & 800 & 79.38 & 70.30 & 80.15 & 76.85 \\
Qwen3.8-27B$^{\dagger}$ & 1000 & 79.09 & 68.13 & 79.29 & 78.53 \\
Nemotron 3 Nano Omni & 200 & 80.61 & 55.38 & 67.88 & 64.50 \\
Nemotron 3 Nano Omni & 300 & 76.81 & 54.68 & 63.67 & 61.26 \\
Nemotron 3 Nano Omni & 400 & 78.01 & 51.38 & 61.52 & 59.41 \\
Nemotron 3 Nano Omni & 600 & 76.74 & 51.54 & 60.11 & 58.71 \\
Nemotron 3 Nano Omni & 800 & 79.05 & 51.43 & 63.49 & 57.72 \\
Nemotron 3 Nano Omni & 1000 & 77.29 & 49.29 & 58.18 & 56.79 \\
Gemma-4-12B-it & 200 & 72.96 & 51.93 & 59.60 & 58.75 \\
Gemma-4-12B-it & 300 & 70.51 & 48.71 & 58.63 & 55.76 \\
Gemma-4-12B-it & 400 & 68.51 & 46.61 & 54.98 & 54.63 \\
Gemma-4-12B-it & 600 & 69.41 & 44.61 & 54.05 & 50.04 \\
Gemma-4-12B-it & 800 & 66.14 & 42.48 & 51.88 & 47.12 \\
Gemma-4-12B-it & 1000 & 63.09 & 40.02 & 51.22 & 48.19 \\
 
\bottomrule\end{tabular}
\caption{F1 (0--100) for three models at 200--1,000 paragraphs, with the same 100 memory banks in every cell.
This table uses expanded input budgets, with inference execution configurations adjusted for some long-context conditions (marked $\dagger$ for Qwen27B).
Gemma uses different execution configurations for all-image and some other layouts.}
\label{tab:longmatrix}
\end{table}

\paragraph{Quality and input cost.}
For Nemotron and Gemma, TT has higher mean F1 than II, R050, and R075 at every tested length.
For Qwen27B, R050 exceeds TT at some lengths, but not throughout.
\Cref{tab:qwen27macro} summarizes its 600/800/1000-paragraph results:
R050 and TT have mean F1 of 79.58 and 79.62, respectively, with R050 reducing complete input tokens by 8.70\%.
Their paired difference is -0.04 points, with a 95\% interval of [-4.89, 4.58];
the means are close, but the interval still allows both score decreases and increases.

\begin{table}[H]
\centering\small\begin{tabular}{@{}lrrrrr@{}}\toprule
Layout & F1 & $\Delta$ vs. TT & Paired 95\% CI & Input & Savings (\%) \\\midrule
TT & 79.62 & -- & -- & 99,541 & 0.00 \\
II & 69.91 & -9.70 & [-16.27, -3.59] & 82,157 & 17.46 \\
R050 & 79.58 & -0.04 & [-4.89, +4.58] & 90,883 & 8.70 \\
R075 & 77.23 & -2.38 & [-8.18, +3.18] & 86,433 & 13.17 \\
\bottomrule\end{tabular}

\caption{Qwen27B long-memory results: equal-weight averages across 600/800/1000 paragraphs within each bank, then across 100 banks;
intervals are paired by bank. Input counts are complete native input tokens, including question and template overhead.}
\label{tab:qwen27macro}
\end{table}

\section{Cross-dataset validation}
\label{app:naturalqa}\label{app:transferweb}
This section examines cross-task performance with MiniCPM-V-4.5: first comparing fixed layouts and explaining QuALITY answer parsing,
then testing transfer of the frozen Router, and finally considering original long contexts without length extension.

\subsection{Representation comparisons on other tasks}
\label{sec:fourqa-details}
To test whether mixed-representation gains extend beyond HotpotQA, we compare text, image, and mixed representations on QASPER, MuSiQue-Answerable, and QuALITY,
and further examine how memory length affects the results.
Original-length experiments use the complete content provided by each dataset; extension experiments keep target documents and questions unchanged while progressively adding background material.
Both use MiniCPM-V-4.5 without retrieval, summarization, or fine-tuning.

Sample sizes appear in Table~\ref{tab:cross-task-cohorts}.
For each question, four representations of identical content are compared: all-text (TT), all-image (II),
text first then images (TI50), and images first then text (IT50).
Each mixed layout converts half the pages to images; with an odd page count, the middle page remains text.
These layouts are fixed in advance, not selected by a Router.
\begin{table}[H]
\centering\small\setlength{\tabcolsep}{8pt}
\begin{tabular}{@{}lrr@{}}\toprule
Dataset & Original length: source units / questions & Extended length: source units / questions \\\midrule
QASPER & 200 / 472 & 187 / 447 \\
MuSiQue-Answerable & 200 / 200 & Not conducted \\
QuALITY & 100 / 200 & 93 / 186 \\\bottomrule
\end{tabular}
\caption{Sample sizes for development-set subsets. Source units are papers for QASPER, articles for QuALITY, and memory banks for MuSiQue.
Extended-length experiments use subsets of the original-length samples, not additional independent source units.}
\label{tab:cross-task-cohorts}
\end{table}

Source units in each task are selected by hash. QASPER uses at most three questions per paper and excludes questions with \texttt{FLOAT SELECTED}
evidence in any annotation, retaining other unanswerable labels and multiple references; this filters entire questions, not just evidence strings.
Source text is divided into segments of at most 1600 characters, with at most ten segments per $1024\times1024$ image.
Generation is greedy and non-thinking, with a total input/output budget of 40,960 positions and at most 256 output tokens.
All planned questions remain in the scoring denominator: rendering failures score zero, and answers reaching the output cap remain scored.
Statistical handling of shared source units appears in \cref{sec:uncertaintycomparisons}.

\label{sec:fixedgrowth}\label{sec:growthappendix}\label{sec:growthaudit}
To examine representations in longer memories, extension experiments select source units with fewer than 7800 original-text tokens and append background documents from the same dataset's training set.
The target document always comes first and is clearly distinguished from the background.
Background is selected by fixed source rules, without questions, answers, or relevance; duplicate IDs, content, and identical paragraphs are excluded.
Longer versions retain all content from shorter versions, extending successively to 8k, 16k, 24k, and 32k.
These numbers are construction-time lower bounds on \textbf{source-text length}, not the final input-token counts received by the model;
retaining complete document units can make actual source length slightly exceed the lower bound.
The QuALITY extension experiment began only after QASPER TI50 passed the prespecified test,
which required exceeding both endpoints at 24k and 32k and passing an adjusted test of the mean difference at long lengths.

At original lengths, TT has the highest overall mean score on all three tasks, II has the lowest input cost,
and both mixed layouts lie between them in score and input cost (\cref{tab:fourqa}).
Thus, no mixed layout exceeds both all-text and all-image in these tests without content extension.

Adding background material changes the representation comparison for QASPER. At 24k and 32k,
TI50 has F1 of 28.53 and 22.50, respectively, exceeding both TT and II
while using less complete input than TT; at 8k, TT still has the highest mean F1 (\cref{fig:qasper-growth-main}).
IT50, which places images in the front half, does not achieve the same gains.
The target document is first here, and TI50 retains the front pages as text, so these results correspond to this specific combination of content position and layout.

QuALITY shows a different length trend. Under answer parsing that allows an explanation after the option number,
TI50 has the highest mean accuracy at 16k, whereas II has the highest mean at 24k and 32k.
Mixed-layout gains therefore do not necessarily increase as memory grows.
This parsing rule is a post-hoc analysis; the original strict scores and all alternative parsing results appear in \cref{sec:quality-scoring-details}.

\subsection{QuALITY answer parsing and accuracy}
\label{sec:quality-scoring-details}
QuALITY is multiple-choice, but the model sometimes outputs only an option number and sometimes adds an explanation.
Table~\ref{tab:growthparsing} compares accuracy for the same answers under three rules:
\textbf{original strict scoring} accepts only a single option digit, ignoring leading/trailing whitespace;
\textbf{explicit-answer parsing} allows an unambiguous number with an explanation, rejecting multiple selections and conflicts between the number and option text;
\textbf{exact option matching} additionally accepts complete, normalized option text, without fuzzy matching.
These are option-extraction rules; sensitivity checks for the answer metrics themselves appear in \cref{sec:answerformat}.

The latter two rules are post-hoc analyses developed after inspecting strict scores and some answers; option extraction does not read gold answers,
applies uniformly across all layouts and lengths, and does not replace the prespecified long-length test.
\begin{table}[H]
\centering\small\setlength{\tabcolsep}{9pt}
\begin{tabular}{@{}lrrrr@{}}\toprule
Source-text length & TT & II & TI50 & IT50 \\\midrule
\multicolumn{5}{@{}l}{\textit{Explicit-answer parsing (post hoc)}} \\
8k & 69.35 & 61.29 & 70.43 & 59.68 \\
16k & 46.77 & 52.15 & 61.83 & 43.55 \\
24k & 26.34 & 48.39 & 46.77 & 26.88 \\
32k & 0.54 & 45.16 & 36.02 & 10.75 \\
\midrule
\multicolumn{5}{@{}l}{\textit{Original strict scoring}} \\
8k & 59.68 & 61.29 & 68.28 & 59.68 \\
16k & 1.61 & 52.15 & 38.71 & 40.86 \\
24k & 0.54 & 47.85 & 5.91 & 9.14 \\
32k & 0.00 & 44.09 & 6.45 & 0.54 \\
\midrule
\multicolumn{5}{@{}l}{\textit{Exact option matching (post hoc)}} \\
8k & 69.35 & 61.29 & 70.43 & 59.68 \\
16k & 47.31 & 52.15 & 61.83 & 43.55 \\
24k & 26.88 & 48.39 & 46.77 & 26.88 \\
32k & 0.54 & 45.16 & 36.02 & 10.75 \\
\bottomrule\end{tabular}

\caption{QuALITY fixed-layout accuracy (\%). Each length uses the same 93 articles and 186 questions;
the three blocks apply different parsing rules to the same answers. For TT at 32k, 180/186 answers reach the
256-token output cap and are still scored as generated.}
\label{tab:growthparsing}
\end{table}

At 16k, TT accuracy changes from 1.61\% under strict scoring to 46.77\% with explicit parsing,
TI50 from 38.71\% to 61.83\%, while II remains at 52.15\%.
Allowing explanations after option numbers thus changes not only absolute scores but also the highest-mean layout at that length, from II to TI50.
In contrast, II has the highest mean accuracy under all three rules at 24k and 32k;
adding full option-text matching does not change the highest-mean layout at any length.

\subsection{Cross-task transfer of frozen rules}
\label{sec:transfer}\label{sec:qualityrouterappendix}
The following experiments reuse the MiniCPM Router calibrated on HotpotQA, without recalibration on target datasets.
Unlike the fixed front/back layouts in C.1, the Router selects TT, R050, or R075 by source-text length, assigning image pages by the frozen hash rule.

\paragraph{Original-length transfer.}
One natural-memory study without length extension includes scorable samples of 94 QASPER papers, 48 SQuAD articles, and 100 MS MARCO candidate-passage sets.
This is not the fixed-layout sample in C.1.
The Router mostly selects all-text: relative to TT, QASPER's F1 difference is +0.31 points, arising from just one paper switched to a mixed layout;
SQuAD's is -0.65 points, while MS MARCO always selects TT and has identical scores.

\paragraph{Extended-length transfer.}
A separate study keeps target content and questions unchanged while progressively appending background material from the same dataset's training set.
Background is not reused across targets and grows in nested form with length; targets are assigned fixed front, middle, or back positions by source unit.
Questions explicitly identify the target document, so this measures target-cued reading performance.
QASPER and MS MARCO exclude targets from the original-length study above; SQuAD reuses 22 of its articles, so there is source reuse.
On this sample, the frozen rule selects TT at natural length/8k, R050 at 16k, and R075 at 24k/32k; 32k is outside the calibration range.

At 32k, the Router improves over TT by 20.18 and 25.19 F1 points on QASPER and SQuAD, respectively,
reducing complete input by 52.92\% and 61.04\%. All-image still has higher mean F1 on both tasks at that length.
Gains do not hold at every length: on SQuAD at 16k, the Router is 9.76 F1 points below TT.
These results show that frozen rules can improve quality and input cost in some long-memory conditions on other tasks, but do not always select the highest-scoring layout.
Sample coverage appears in Table~\ref{tab:transferaccounting}.
\begin{table}[H]
\centering\small\setlength{\tabcolsep}{8pt}
\begin{tabular}{@{}lrrrl@{}}\toprule
Dataset & Frozen targets & QA source units & Questions & Scored source units by length \\\midrule
QASPER & 48 & 47 & 112 & 47/47/46/46/46 \\
SQuAD & 22 & 22 & 66 & 22/22/22/22/22 \\
MS MARCO & 96 & 96 & 96 & 96/95/89/86/85 \\\bottomrule
\end{tabular}
\caption{Sample coverage for extended-length transfer. The final column corresponds to natural length/8k/16k/24k/32k,
using source units completed by all six methods at that length.
One QASPER target has no eligible QA and is not scored zero; MS MARCO retains three unanswerable examples.}
\label{tab:transferaccounting}
\end{table}
Background pages for one QASPER target fail to render at three lengths because of missing glyphs; some length versions of 11 MS MARCO targets encounter the same issue.
The shared rendering check blocks every method for those versions, including TT before inference, so these are not capacity failures of all-text itself.
Answers reaching the output cap retain their actual outputs and remain scored.

\paragraph{MS MARCO task metrics.}
Complete answers are rescored post hoc using the Microsoft ROUGE-L/BLEU core and lowercase English tokens from spaCy 3.7.5,
not a reproduction of the historical tokenization environment or leaderboard. At 32k, 82 answerable source units are used
(96 minus 11 blocked and 3 gold-unanswerable), without excluding model abstentions or answers reaching the output cap.
\begin{table}[H]
\centering\small
\begin{tabular}{@{}lrrr@{}}\toprule
Method & ROUGE-L & Corpus BLEU-1 & Capped answers \\\midrule
TT & 10.18 & 5.22 & 41 \\
II & 29.74 & 8.64 & 0 \\
R025 & 27.48 & 18.70 & 5 \\
R050 & 31.93 & 33.00 & 1 \\
R075 & 31.63 & 26.82 & 0 \\
Router & 31.63 & 26.82 & 0 \\
 
\bottomrule\end{tabular}
\caption{Descriptive task scores (0--100) on the same 82 source units at 32k. Router is identical to R075;
R050 has the highest mean on both metrics, and historical F1 intervals do not transfer to these metrics.}
\label{tab:msmarco-metrics}
\end{table}
Historical F1
is retained as a supplementary diagnostic: TT/Router at 32k scores 7.81/31.45 (85 source units, including three unanswerable examples);
scoring rendering failures as zero and retaining all source units gives pipeline scores of 6.92/27.85 (96 source units).
On the same 85 source units completed at every length, paired Router--TT differences at 24k/32k remain positive;
this completed-source comparison does not replace all-source results that include failures.

\paragraph{QuALITY.}
On the same 93 articles and 186 questions from \cref{sec:fourqa-details}, the MiniCPM Router is not recalibrated;
it still selects TT, R050, or R075 using frozen length thresholds, assigning image pages by hash.
Original-text tokens are counted directly here, excluding paragraph IDs and titles from the old input format; 32k is outside the original calibration range.
With explicit-answer parsing, Router accuracy at 24k and 32k is 41.94\% and 37.63\%, respectively,
above TT's 26.34\% and 0.54\%, with complete input reduced by 22.47\% and 22.78\%; II still has higher mean accuracy.
The parsing rule was fixed before this Router evaluation, but its scoring of the original fixed layouts remains post hoc;
TT output-cap counts at 32k appear in \cref{sec:quality-scoring-details}.

\subsection{Representation comparisons on original long contexts}
\label{sec:sensitivityappendix}
The controlled-growth experiments above extend memory by adding background material and provide target-document cues.
We now turn to original long contexts without length extension or target-document cues.
LongBench v2 uses 93 complete single-/multi-document contexts meeting the 8k--32k source-length criterion,
retaining the full text without truncation. MiniCPM's calibrated thresholds are retained;
routing features use original context length, and questions are appended only after the representation is frozen.
Of these, 53 source units pass character and boundary checks; the other 40 contain unsupported characters and fall back to TT under the prespecified rule.
All TT inputs fit model capacity; generation settings appear in \cref{sec:prompt}, and scoring rules in \cref{sec:metriccontracts}.
\begin{table}[H]
\centering\small\setlength{\tabcolsep}{5pt}
\begin{tabular}{@{}lrrrr@{}}\toprule
 & \multicolumn{2}{c}{All 93 source units} & \multicolumn{2}{c}{Common 53 source units} \\
\cmidrule(lr){2-3}\cmidrule(l){4-5}
Method & Accuracy & Mean complete input & Accuracy & Mean complete input \\\midrule
TT & 20.43 & 20,396 & 15.09 & 19,316 \\
Fixed II$^\dagger$ & 34.41 & 12,760 & 39.62 & 5,916 \\
Fixed R050$^\dagger$ & 30.11 & 16,668 & 32.08 & 12,773 \\
Fixed R075$^\dagger$ & 35.48 & 14,741 & 41.51 & 9,393 \\
TT/II rule & 30.11 & 13,570 & 32.08 & 7,339 \\
Router & 33.33 & 15,981 & 37.74 & 11,569 \\
\bottomrule\end{tabular}

\caption{LongBench v2 accuracy (\%) and mean complete input tokens.
Every method on all 93 source units includes 40 TT fallbacks; the common 53 source units are a subset without these fallbacks.
The TT/II rule selects between TT and II; the Router selects among TT, R050, and R075.
$\dagger$ denotes retrospective fixed-layout controls computed by reusing existing answers.
Parentheses below contain 95\% confidence intervals for paired differences.}
\label{tab:naturalpolicies}
\end{table}
Across all 93 source units, the Router with fallback improves accuracy over TT by 12.90 percentage points
([5.38,20.88]) while reducing complete input by 21.64\%.
Relative to the TT/II rule, however, it gains only 3.23 points ([-4.44,10.64]) and uses 17.77\% more input,
showing no clear advantage; retrospective fixed II/R075 instead have higher mean accuracy and lower input cost.

\section{Supplementary controls and operational boundaries}
\label{app:controls}
This section supplements the representation comparisons by examining model adaptation, input and page settings, answer scoring, and actual runtime overhead separately.
\subsection{Model adaptation and supplementary controls}
\paragraph{DeepSeek-OCR layout and training.}\label{sec:readercontrols}
These controls start from DeepSeek-OCR weights already adapted with QA LoRA and compare text and single-image QA on 200 held-out source examples each from SQuAD and MS MARCO.
With the starting weights fixed and equal image cost at the 1024-pixel setting, compact typesetting raises SQuAD F1 by 19.58 points, with no clear improvement on MS MARCO.
During continued training, adding data from both tasks raises compact-image MS MARCO F1 by 5.36 points over HotpotQA-only training.
However, this method remains 8.03 points below the corresponding all-text result, with 65.28\% complete-input savings;
on the shorter SQuAD inputs, image/text F1 is 67.98/82.14, while input instead increases by 51.10\%.
MS MARCO F1 here is a custom diagnostic; evaluation and training source units are disjoint, but come from the same task datasets.

\paragraph{DeepSeek complete memory and pagination.}\label{sec:dscomplete}
Keeping the above weights trained with task-domain data fixed, we calibrate on 50 development banks and validate on 100 new banks at 12/20/40/60 paragraphs.
The selected rule mostly retains all-text, converting only the final 25\% of paragraphs in some long memories into a single image;
its F1 difference from TT is +0.026 [-1.25,1.33] points, total complete input decreases by 4.57\%, and II scores 20.78 F1, with overflows scored zero.
A separate pagination diagnostic without additional training reuses 20 development banks: paginated/single-dense-image/TT F1 is 18.77/9.40/52.31.
Pagination scores higher than a single image but remains below TT, reducing complete input by 68.79\%; this comparison changes both density and visual budget.

\paragraph{Other selectors and early Qwen8B.}\label{sec:qwen-details}
Early four- and seven-candidate Ridge selectors did not exceed the post-hoc reference selecting the best fixed layout by length on their respective validation sets.
That post-hoc reference uses validation scores, unlike the calibration-selected fixed layout in \cref{tab:controls}, which uses only the calibration set.
In another endpoint diagnostic on 40 SQuAD articles, Qwen8B has a higher II mean than TT at the 224k reference length;
after uniformly excluding source units that reach the output cap, the difference interval spans zero, and the tested selection rule also shows no advantage over both endpoints.
These supplementary studies use different source units and settings from the primary comparison in Section B; the complete Qwen8B seven-layout comparison appears in \cref{sec:qwen-full-details}.

\subsection{Web tasks and page-density controls}
\label{sec:fourweb}\label{sec:formatdensity}
\paragraph{Input capacity.}
The following experiments use MiniCPM-V-4.5. The primary Mind2Web study includes 200 tasks with 1518 offline next-step predictions,
with step success averaged within tasks and then across tasks. Without additional background events,
II increases capacity coverage over TT from 20.16\% to 72.00\%, and step success across all planned samples
from 1.09\% to 2.27\%. On the 199 tasks and 306 steps that fit capacity under all four representations,
TT/II success rates are 4.19/4.86\%, with a 95\% difference interval of [-0.25,1.76] percentage points.
All-image accommodates more input, but its action-prediction advantage on the common-capacity subset remains unclear.
Rendering failures remain in scoring; unrun items are not assigned zero scores.

\paragraph{Output format.}
The output-format control separately samples 64 Mind2Web tasks from the official training set that were not used for configuration selection, taking one step per task.
After the prompt explicitly specifies JSON fields and allowed operation types,
II's valid-JSON rate rises from 26.56\% to 89.06\%, but step success is 5/64 (7.81\%).
Improved output format therefore does not eliminate errors in element selection and action prediction.

\paragraph{Page density.}
The page-density control separately uses 200 held-out source units each from the official QASPER and MuSiQue training sets, none used for configuration selection,
not the development-set samples in C.1. Complete content and modality assignment are held fixed while the per-page limit decreases from ten segments to five.
MuSiQue II gains 9.19 F1 percentage points, while mean complete input tokens rise from 785.3 to 1455.3,
and its F1 remains below TT. Paired change intervals for QASPER and for the mixed layouts on both datasets all span zero.
Sparser pages change pagination boundaries and increase the visual budget, so this comparison captures joint changes in quality and cost.
A separate inspection of layout records for 100 memory banks comprising 5200 pages finds a median area fraction outside the overall bounding rectangle of paragraph boxes of 16.89\%.
This is margin area computed from layout coordinates, not a white-pixel fraction; the statistic describes page-space distribution
and does not directly test the effect of whitespace on token cost or QA quality.

\subsection{Answer-scoring sensitivity}
\label{sec:answerformat}
Rescoring saved answers from 100 HotpotQA memory banks each for MiniCPM and Qwen8B reproduces the original F1 results.
This check is limited to the two HotpotQA answer sets and does not cover the cross-dataset studies in \cref{app:naturalqa}.
To examine sensitivity to scoring, we additionally compute reference-answer containment: whether the normalized reference answer
appears as a contiguous word sequence in the full output; yes/no requires a matching first output word.
\Cref{tab:score-sensitivity} first averages each study's four lengths within each bank, then compares fixed layouts with TT.
The two scoring conventions yield different advantage magnitudes, and all containment-difference intervals span zero.

\begin{table}[H]
\centering\small
\begin{tabular}{lll}\toprule
Fixed-layout contrast & Standard F1 difference & Containment difference \\\midrule
MiniCPM R075 $-$ TT & +9.65 [3.62,15.56] & +0.75 [-5.50,6.75] \\
Qwen8B II $-$ TT & +9.74 [4.42,15.15] & -4.50 [-10.75,1.75] \\\bottomrule
\end{tabular}
\caption{Scoring sensitivity on identical answers. F1 is on a percentage scale, and containment differences are in percentage points;
MiniCPM aggregates 60/100/160/200 paragraphs and Qwen8B aggregates 480/800/1280/1600, paired within their respective source units.
Brackets show 95\% intervals paired by memory bank, without multiple-comparison correction. Containment is a supplementary post-hoc check, not a replacement for standard F1.}
\label{tab:score-sensitivity}
\end{table}

We also deliberately select 58 distinct answers from cases where the two metrics disagree, for review in two independent contexts of the same AI model.
The AI review flags both answers that address the question but receive low F1 because of verbosity and incorrect answers containing the reference word sequence.
These judgments lack human annotation, and the sample is not random, so they cannot estimate overall correctness or the proportion attributable to format.
Standard F1 remains the primary scoring metric; answer containment is used only to examine the effect of answer form, not as a substitute for semantic correctness.

\subsection{Preparation and query overhead}
On the same H100, MiniCPM-V-4.5 is timed on eight memory banks at 60/100/160/200 paragraphs,
with three repeats per condition. Preparation includes content reconstruction, rendering, serialization, and routing;
the query stage includes native preprocessing, integrity checks, and generation for each question.
The model remains loaded, without cross-question KV or visual caching.

\begin{table}[H]
\centering\small\begingroup
\setlength{\tabcolsep}{5pt}
\begin{tabular}{@{}lrrrrrr@{}}\toprule
Policy & Preparation & \multicolumn{2}{c}{Query} & \multicolumn{2}{c}{Preparation + query} & \shortstack{Peak GPU\\memory} \\
\cmidrule(lr){3-4}\cmidrule(lr){5-6}
 & & \multicolumn{1}{c}{One question} & \multicolumn{1}{c}{Three questions (total)}
     & \multicolumn{1}{c}{One question} & \multicolumn{1}{c}{Three questions (total)} & \\\midrule
TT & 0.003 & 1.396 & 3.700 & 1.399 & 3.703 & 21.230 \\
II & 1.501 & 1.870 & 5.572 & 3.371 & 7.073 & 22.693 \\
Fixed R050 & 0.756 & 1.450 & 4.248 & 2.206 & 5.005 & 20.562 \\
Fixed R075 & 1.098 & 1.635 & 4.821 & 2.733 & 5.918 & 21.509 \\
TT/II rule & 1.107 & 1.634 & 4.760 & 2.741 & 5.867 & 22.200 \\
Frozen Router & 0.782 & 1.388 & 4.111 & 2.170 & 4.893 & 20.953 \\
\bottomrule\end{tabular}
\endgroup

\caption{Measured means for preparation and queries. Times are in seconds; peak GPU memory is the mean peak allocated memory in three-question trials (GiB).
Lengths and repeats are averaged within each bank, then across eight banks. Preparation is counted once; three-question time is cumulative for three consecutive questions on the same memory.
Totals sum separately measured preparation and query times, not full service latency; policies with identical inputs reuse query measurements.}
\label{tab:runtime}
\end{table}
Router and TT have similar single-question query times (1.388 vs. 1.396 seconds),
but Router takes longer for three questions cumulatively (4.111 vs. 3.700 seconds). Including one-time preparation,
total single- and three-question times are 55.0\% and 32.1\% higher than TT, respectively.
In the current implementation without cross-question caching, fewer input tokens do not translate into lower total time.
These timings include input checks and measurement instrumentation overhead, and output lengths differ across methods.

\end{document}